\documentclass[journal]{IEEEtran}

\usepackage{amsmath,amssymb}
\usepackage{graphicx}
\usepackage{cite}

\usepackage{booktabs}
\usepackage{multirow}
\usepackage{array}
\usepackage{makecell}
\usepackage{algorithm}
\usepackage{algorithmic}

\title{FFusion-ASNet: A Fourier-Fusion Dual-Branch Network With Architecture Search for Seismic Interpolation Across Large Contiguous Gaps}

\author{Anxiang~Di, Jiangshe~Zhang, Baisong~Jiang, Xiaoli~Wei, Chunxia~Zhang,~\IEEEmembership{Member,~IEEE,} and Yuanzhong~Chen\thanks
{This work was supported in part by the National Natural Science Foundation of China under Grant 12371512. \emph{(Corresponding author: Jiangshe Zhang.)}}\thanks
{Anxiang Di, Jiangshe Zhang, Baisong Jiang, and Chunxia Zhang are with the School of Mathematics and Statistics, Xi'an Jiaotong University, Xi'an, Shaanxi 710049, China (e-mail: jszhang@mail.xjtu.edu.cn).}\thanks
{Xiaoli Wei is with the School of Business, Beijing Wuzi University, Tongzhou District, Beijing 101149, China, and also with the Beijing Key Laboratory of Smart Supply Chain Application and Risk Management, Beijing 101149, China.}\thanks
{Yuanzhong Chen is with BGP Inc., CNPC, China.}}

\begin{document}
\bstctlcite{FFusionBSTcontrol}
\pagestyle{plain}
\maketitle
\thispagestyle{plain}

\begin{abstract}
	Seismic trace interpolation helps preserve reflection continuity for stacking and imaging. Across a large contiguous gap, a reconstruction can match the waveforms at both edges yet fail to follow the trajectory of a reflection through the gap. We propose FFusion-ASNet, a dual-branch network that combines local waveform features and global Fourier features in different proportions across its two branches. Because masking consecutive traces spreads spectral energy across neighboring wavenumbers, we use spectral convolutions to aggregate nearby coefficients. Differentiable architecture search selects the kernel size in each module and the connections between branches. We also introduce a bilateral coherence-weighted loss that assigns greater weight to magnitude and phase errors in spectral components with strong, coherent energy on both sides of the gap. We evaluate the method on synthetic SEG C3 data and field data from Mobil AVO Line 12 and the Netherlands F3 survey. In full-section tests with gaps spanning 30\% and 50\% of the input window, FFusion-ASNet achieves the highest pooled signal-to-noise ratio among six methods on all three datasets. It also yields the lowest mean squared error in the gap interior in all six settings. In patch tests on SEG C3 and Mobil AVO, it ranks first in signal-to-noise ratio in seven of eight settings.
\end{abstract}

\begin{IEEEkeywords}
	Seismic data interpolation, large contiguous gaps, fast Fourier convolution, differentiable architecture search, local spectral coherence.
\end{IEEEkeywords}

\section{Introduction}
\label{sec1}
High-quality seismic data are essential for reliable subsurface characterization and subsequent processing, including velocity analysis, stacking, and imaging. However, practical seismic acquisition is often constrained by survey geometry, inaccessible areas, equipment failures, and operational costs, resulting in incomplete spatial sampling and missing traces. Depending on the acquisition conditions, missing traces may be regularly spaced, randomly distributed, or concentrated in contiguous gaps. Such data loss can disrupt the continuity and coherence of seismic events, degrade the representation of subsurface structures, and introduce artifacts into subsequent processing and imaging. Large contiguous gaps pose a particularly challenging reconstruction problem because an extended region lacks direct observations, making the recovery of coherent reflection events and waveform details heavily dependent on the surrounding available traces. 

Model-driven approaches to seismic interpolation use physical or statistical constraints to infer missing traces. Prediction filters exploit the local predictability of seismic events~\cite{spitz_Seismic1991,chen_5D2021}, while wave-equation methods use offset or shot continuation to reconstruct unrecorded data~\cite{Fomel_SeismicReflection2003}. Other approaches exploit sparsity in the Fourier or curvelet domain~\cite{Sacchi_InterpolationFourier1998,Zwartjes_Fourier2006,herrmann_Nonparametric2008,wang2016jstars_iwpocs} or the low-rank structure of seismic data matrices~\cite{Ma_Three2013,Zhang_Nonconvex2019,Niu2022Lowrank}. For a wide gap, local prediction is particularly challenging because a filter centered deep inside the gap may have no observed traces within its support.

\begin{figure*}[!t]
	\centering
	\includegraphics[width=\textwidth]{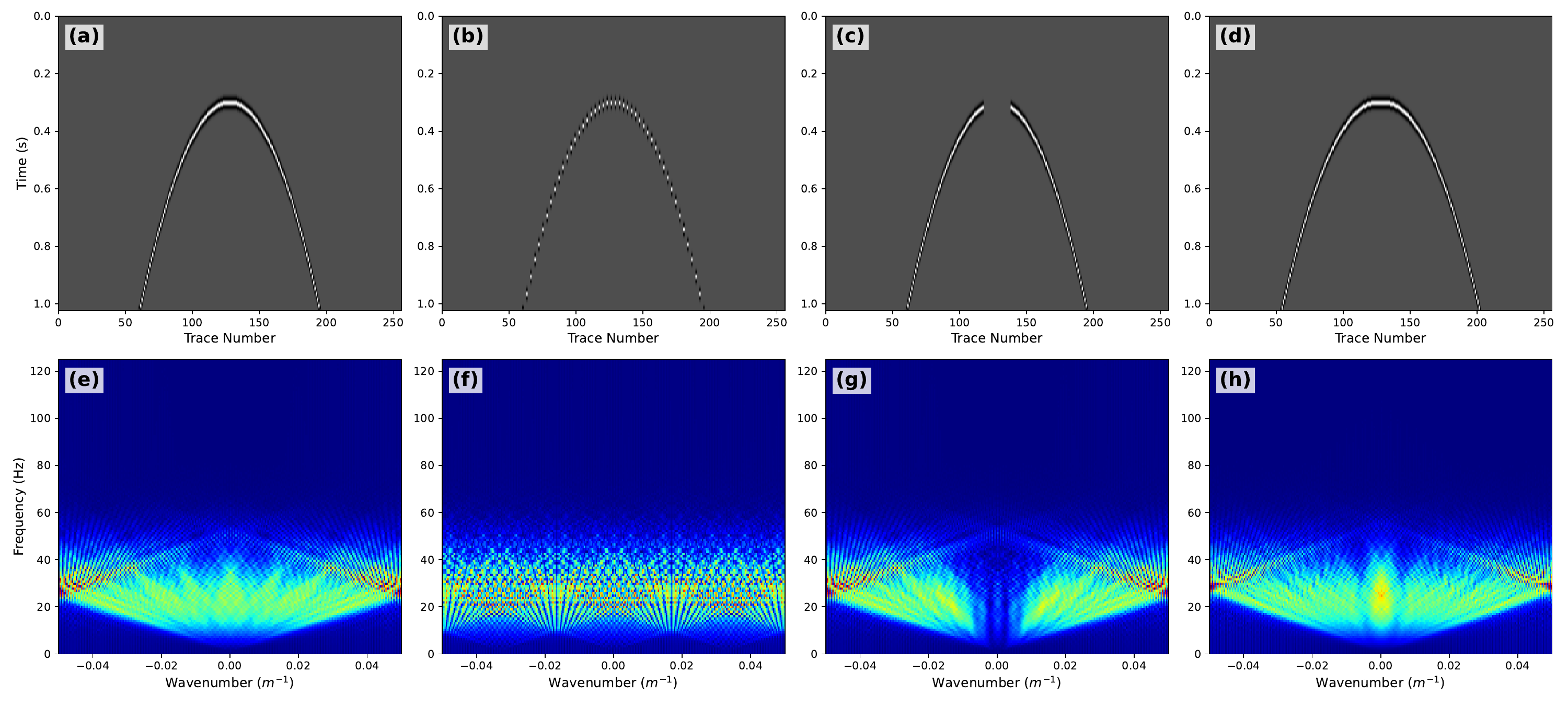}
	\caption{Effects of trace sampling and event geometry on the F--K spectrum. (a) A fully sampled parabolic event. (b) The event in (a) with every third trace removed. (c) The event in (a) with a contiguous gap of 20 missing traces. (d) A composite event formed from two parabolic segments. (e)--(h) F--K spectra corresponding to (a)--(d), respectively.}
	\label{fig:method_test}
\end{figure*}

Data-driven methods for seismic interpolation include convolutional autoencoders~\cite{mandelli2018seismic,wang_Seismic2020}, U-Net variants~\cite{fang_Seismic2021,wu2023seismic}, residual networks~\cite{Wang2018ResNet,liu_Seismic2022}, and conditional generative adversarial networks~\cite{oliveira_Interpolating2018}. The choice of training masks affects how these models generalize. Park et al.~\cite{park2025generalization} trained a single model on multiple missing-trace patterns, while Yang et al.~\cite{yang2025targeted} tailored training examples to fixed gaps in vertical seismic profiles. For networks built from local convolutions, the sampling pattern determines how far information must travel from observed traces to reach each missing trace.

This distance can vary considerably even at a fixed missing ratio. Consider a 128-trace window with 50\% of the traces missing. If every other trace is missing, each missing trace lies one trace interval from the nearest observation. If the central 64 traces are missing, this distance reaches 32 trace intervals at the center. Over such a distance, changes in event slope can cause linear extrapolations from the two sides of the gap to predict different arrival times. A reconstructed event may therefore match the observed waveforms at both boundaries yet deviate from its true trajectory in the gap interior.

Several approaches recover consecutively missing traces in stages. He et al.~\cite{he2021seismic} developed a multistage training procedure, and Wei et al.~\cite{wei2022hybrid} used a hybrid loss to guide coarse-to-fine reconstruction. In C2S-Net, Tian et al.~\cite{tian2026c2snet} estimated the reliability of intermediate predictions so that later stages could focus on uncertain regions. Other approaches include conditional Wasserstein generative adversarial networks for large gaps~\cite{wei2022big} and self-supervised reconstruction of consecutively missing traces~\cite{huangSelfSupervisedDeepLearning2022}.

To capture event structure across gaps, researchers have explored attention mechanisms~\cite{yu2021attention,LiConsecutively2022}, wavelet-based Swin residual networks~\cite{liuConsecutivelyMissingSeismic2023}, and feature restoration in U-Net~\cite{tianFRUNetFeatureRestorationBased2025}. Wei et al.~\cite{wei_Seismic2024} used coherence-corrected resampling to incorporate observed traces into reverse diffusion. Their subsequent Diff-SpaFormer model~\cite{wei2026diffspaformer} combines a diffusion prior with sparse channel attention and requires only a few reverse diffusion steps during inference. For wide gaps, the network must integrate information from both flanks while preserving the local slope and waveform details that distinguish neighboring reflections.

Fast Fourier Convolution (FFC)~\cite{LuFFC2020} enables nonlocal feature interactions through Fourier transforms and has been used for image restoration~\cite{Suvorov_2022_WACV}. For large-gap seismic interpolation, Jiang et al.~\cite{jiang2026ssipocs} combined an FFC branch for global context with a spatial branch for local waveform features in SSI-POCS. In conventional FFC, $1\times1$ spectral convolutions mix channels at each spectral location independently.

Fig.~\ref{fig:method_test} illustrates how changes in the time--space domain affect the frequency--wavenumber (F--K) spectrum. Panels (a) and (e) show the reference event and its spectrum. Regular trace removal produces repeated spectral patterns [(b), (f)]. Near zero wavenumber, a contiguous gap reduces energy [(c), (g)], whereas a change in event geometry concentrates energy [(d), (h)]. These patterns span neighboring frequencies and wavenumbers, motivating joint processing of nearby spectral coefficients. Larger kernels capture broader spectral context but require more parameters. To balance model size and reconstruction accuracy, we use differentiable neural architecture search (NAS) to jointly select layer-specific kernel sizes and interbranch connections. A shared supernetwork allows us to optimize both choices without training each candidate architecture separately.

\begin{figure*}[!htbp]
	\centering
	\includegraphics[width=6in]{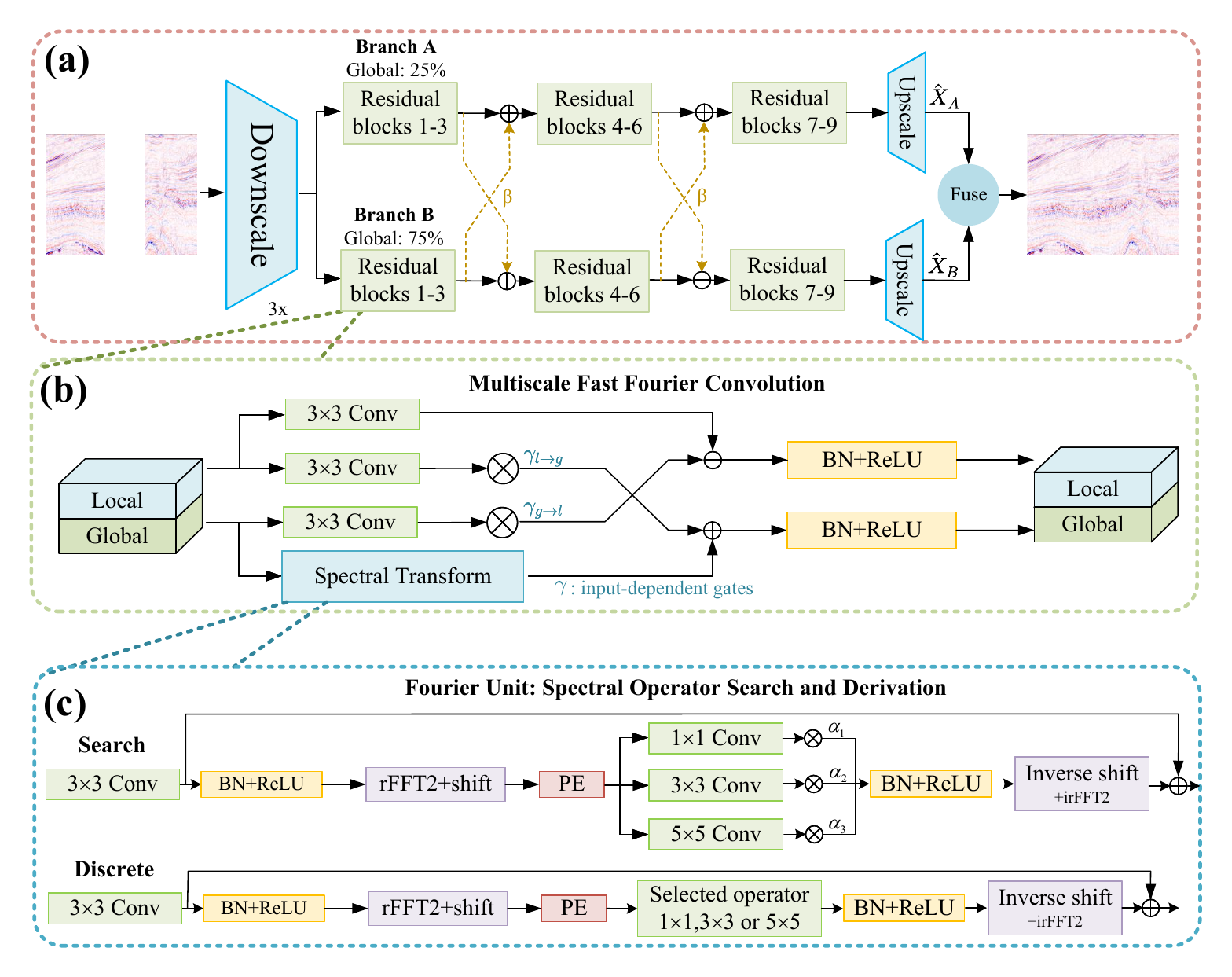}
	\caption{Overall architecture of FFusion-ASNet. (a) Asymmetric dual-branch reconstruction network with candidate interbranch connections. (b) Multiscale fast Fourier convolution (MFFC) module. (c) Spectral transform during architecture search and after discrete architecture derivation.}
	\label{fig:overall}
\end{figure*}

Previous studies have incorporated F--K information into reconstruction objectives to encourage spectral consistency \cite{ParkFKloss2022,PicettiAnti2021}. Pointwise reconstruction losses and full-patch spectral magnitude losses constrain sample-wise errors and overall spectral distributions, respectively, while the local geometric information available in the observed traces remains insufficiently exploited by these objectives. In particular, the local slope of a seismic event is reflected in the spatial variation of its spectral phase, allowing local F--K coherence to characterize its geometric structure. For large contiguous gaps, the coherence of spectral components can be estimated separately from the adjacent observed traces on both sides of the gap. Their common spectral support can then be used to weight the complex-spectral reconstruction errors within the missing region, translating local geometric information from the observed traces into direct supervision of spectral magnitude and phase.

We propose a Fourier-fusion dual-branch network with architecture search (FFusion-ASNet) for seismic data interpolation with large contiguous gaps. The network employs two reconstruction branches with different proportions of local and global feature channels. Spectral convolutions with different kernel sizes are incorporated into the spectral transforms to aggregate features over different spectral neighborhoods. The spectral kernel sizes and interbranch connections are jointly optimized through differentiable architecture search, followed by discrete architecture derivation and training from scratch. Furthermore, we introduce a bilateral coherence-weighted complex-spectral loss that uses local F--K coherence and spectral power estimated from the observed traces on both sides of the gap to weight the complex-spectral residual within the missing region. 

The main contributions of this work are summarized as follows:

\begin{itemize}
	\item \textbf{Differentiable architecture search for spectral reconstruction.} We develop an asymmetric dual-branch reconstruction network with candidate spectral convolutions of different kernel sizes and candidate interbranch connections. Differentiable architecture search jointly optimizes the spectral kernel selection and interbranch connections, followed by discrete architecture derivation.
	
	\item \textbf{Bilateral coherence-weighted complex-spectral loss.} We develop a reconstruction loss that incorporates the local geometric information of observed seismic events into spectral supervision. Local F--K coherence and spectral power are estimated separately on both sides of the gap to construct bilateral spectral weights, which are applied to the complex-spectral residual within the missing region to provide adaptive magnitude and phase supervision.
	
	\item \textbf{Extensive seismic data experiments. } Experiments on three seismic datasets evaluate reconstruction accuracy under different contiguous gap widths. Controlled ablation studies examine the effects of spectral kernel placement and bilateral coherence weighting.
\end{itemize}

The remainder of this paper is organized as follows. Section~\ref{sec:method} presents the network architecture, joint architecture optimization, and reconstruction objective of FFusion-ASNet. Section~\ref{sec:experiments} describes the experimental setup and reports quantitative and qualitative reconstruction results. Section~\ref{sec:discussion} discusses the effects of architectural configurations, computational efficiency, and the limitations of the proposed approach. Finally, Section~\ref{sec:conclusion} concludes the paper.

\section{Method}
\label{sec:method}

\subsection{Problem Formulation}

Let $\mathbf X\in\mathbb R^{n_x\times n_t}$ denote complete seismic data with $n_x$ traces and $n_t$ time samples per trace. We model incomplete spatial sampling as
\begin{equation}
	\mathbf Y=\mathbf M\odot\mathbf X,
	\label{eq:masked_input}
\end{equation}
where $\odot$ denotes elementwise multiplication and $\mathbf M\in\{0,1\}^{n_x\times n_t}$ is a binary sampling mask. For each trace $i$, $M_{i,t}$ is constant over time and equals one if the trace is observed and zero otherwise. We consider a contiguous gap of $L$ missing traces between two groups of observed traces.

The goal is to infer the missing traces from the observations on both sides of the gap. We learn a reconstruction mapping $f$ that estimates the complete data as
\begin{equation}
	\widehat{\mathbf X}=f(\mathbf Y).
	\label{eq:reconstruction_mapping}
\end{equation}
The product $(\mathbf 1-\mathbf M)\odot\widehat{\mathbf X}$ isolates the estimates within the gap, where $\mathbf 1$ is an all-ones matrix of the same size as $\mathbf M$.

\subsection{Network Architecture of FFusion-ASNet}
\label{subsec:network}

As shown in Fig.~\ref{fig:overall}, FFusion-ASNet consists of a partially shared encoder, two parallel reconstruction branches, two decoders, and a convolutional fusion module. The network incorporates two searchable architectural components: the spectral convolution kernel sizes within each multiscale fast Fourier convolution (MFFC) module and the interbranch connections between the two reconstruction branches. These architectural components are jointly optimized through differentiable architecture search.

The encoder uses 64 initial feature channels and two downsampling stages, with the initial encoding layers shared by both branches and the final downsampling layer specified separately for each branch. Each branch consists of nine residual blocks, each comprising two MFFC modules. The proportions of feature channels assigned to the global pathway in branches A and B are $r_{\mathrm A} = 25\%$ and $r_{\mathrm B}= 75\%$, respectively.

The two decoders restore the original resolution. The fusion module concatenates their outputs along the channel dimension and applies two convolutional layers followed by a transposed convolution. Both decoders and the fusion module use sigmoid output activations.

During architecture search, the supernetwork includes all candidate spectral convolutions and interbranch connections. In the discrete network, the mapping $f$ in Eq.~(\ref{eq:reconstruction_mapping}) is determined by the network weights $\mathbf W$, the selected spectral kernels $\boldsymbol\alpha^{\mathrm d}$, and the retained interbranch connections $\boldsymbol\beta^{\mathrm d}$. Section~\ref{subsec:joint_search} describes how these architectural choices are made.

\subsubsection{Multiscale Fast Fourier Convolution}
\label{subsec:spectral_search}

Fig.~\ref{fig:overall}(b) shows the MFFC module, which adopts the local and global pathways of fast Fourier convolution (FFC)~\cite{LuFFC2020}. Let $\mathbf F\in\mathbb R^{C\times n'_x\times n'_t}$ denote the input feature tensor, with $C$ channels and feature dimensions $n'_x$ and $n'_t$ along the trace and time axes. In branch A, the global feature tensor $\mathbf F_{\mathrm g}$ contains $\lfloor r_{\mathrm A} C\rfloor$ channels, and the local feature tensor $\mathbf F_{\mathrm l}$ contains the remaining channels. The module first combines the pathway contributions and then applies batch normalization (BN) and ReLU to each sum:
\begin{equation}
	\begin{aligned}
		\mathbf F'_{\mathrm l}&=\operatorname{ReLU}\!\bigl(\operatorname{BN}\bigl[
		\operatorname{Conv}_{3\times3}(\mathbf F_{\mathrm l})\\
		&\qquad+\boldsymbol\gamma_{\mathrm g\to\mathrm l}(\mathbf F)\odot
		\operatorname{Conv}_{3\times3}(\mathbf F_{\mathrm g})\bigr]\bigr),\\
		\mathbf F'_{\mathrm g}&=\operatorname{ReLU}\!\bigl(\operatorname{BN}\bigl[
		\boldsymbol\gamma_{\mathrm l\to\mathrm g}(\mathbf F)\odot
		\operatorname{Conv}_{3\times3}(\mathbf F_{\mathrm l})\\
		&\qquad+\operatorname{ST}(\mathbf F_{\mathrm g})\bigr]\bigr).
	\end{aligned}
	\label{eq:ffc_streams}
\end{equation}
The input-dependent gates $\boldsymbol\gamma_{\mathrm g\to\mathrm l}$ and $\boldsymbol\gamma_{\mathrm l\to\mathrm g}$ correspond to $\gamma$ in Fig.~\ref{fig:overall}(b). A pointwise convolution followed by a sigmoid activation generates the two gate maps from the channel-wise concatenation of the local and global features. Each convolution here has its own parameters. $\operatorname{ST}$ denotes the spectral transform.

\subsubsection{Spectral Transform}

Since the sampling mask $\mathbf M$ in Eq.~(\ref{eq:masked_input}) is constant along the time axis, we define a one-dimensional trace mask $\mathbf m\in\{0,1\}^{n_x}$ with $m_i=M_{i,t}$ for all time samples $t$. Under the unnormalized discrete Fourier transform (DFT) convention, the convolution theorem gives
\begin{equation}
	\begin{aligned}
		\bigl[\mathcal F_{x,t}(\mathbf Y)\bigr](\omega,k)
		={}&\frac{1}{n_x}\sum_{\kappa=0}^{n_x-1}
		[\mathcal F_x(\mathbf m)](k-\kappa)\\
		&\quad{}\times[\mathcal F_{x,t}(\mathbf X)](\omega,\kappa).
	\end{aligned}
	\label{eq:mask_spectral_coupling}
\end{equation}
Here, $\mathcal F_{x,t}$ denotes the two-dimensional DFT along the trace and time axes, and $\mathcal F_x$ denotes the trace-axis DFT. At temporal angular frequency $\omega$, $k$ indexes the output wavenumber in the incomplete data and $\kappa$ indexes the contributing wavenumbers in the complete data. Both indices range from $0$ to $n_x-1$. The mask spectrum is periodic with period $n_x$ in the wavenumber index.

Eq.~(\ref{eq:mask_spectral_coupling}) shows that the coupling between wavenumbers depends on the index offset $\Delta k=k-\kappa$. For a gap of $L$ consecutive traces and $\Delta k\neq 0$, the magnitude of the mask spectrum is
\begin{equation}
	\left|[\mathcal F_x(\mathbf m)](\Delta k)\right|
	=\left|\frac{\sin(\pi L\Delta k/n_x)}
	{\sin(\pi\Delta k/n_x)}\right|.
	\label{eq:mask_spectral_magnitude}
\end{equation}
At zero offset, $\left|[\mathcal F_x(\mathbf m)](0)\right|=n_x-L$, the number of observed traces. For $0<|\Delta k|\leq n_x/2$, the spectral magnitude oscillates under an envelope that decreases with $|\Delta k|$. Coupling is therefore generally stronger between neighboring wavenumbers on the periodic grid. Together with the spread of seismic energy across temporal frequencies, this motivates feature aggregation over local F--K neighborhoods.

In conventional FFC~\cite{LuFFC2020}, the $1\times1$ spectral convolution aggregates feature channels at individual spectral locations. To incorporate spectral neighborhood interactions, we introduce $3\times3$ and $5\times5$ convolutions alongside the original $1\times1$ convolution. These three convolutions aggregate features over different neighborhoods in the F--K domain.

As illustrated in Fig.~\ref{fig:overall}(c), the ST first projects the global features through a spatial convolution followed by BN and ReLU. For clarity, we omit the module index $\ell$ from the feature tensors. The preceding analysis uses unnormalized DFTs, whereas the network uses orthonormal FFTs. In each module, the two-dimensional real FFT $\operatorname{rFFT2}_{\mathrm{ortho}}$ acts on the projected features $\mathbf F_{\mathrm p}$ along the trace and time axes of lengths $n'_x$ and $n'_t$, respectively. The encoded features are
\begin{equation}
	\mathbf F_{\mathrm e}=\operatorname{SE}\bigl(\operatorname{PE}\bigl(
	\operatorname{Pack}\bigl[
	\operatorname{fftshift}_x
	(\operatorname{rFFT2}_{\mathrm{ortho}}(\mathbf F_{\mathrm p}))
	\bigr]\bigr)\bigr).
	\label{eq:spectral_feature_encoding}
\end{equation}
Here, $\operatorname{fftshift}_x$ shifts only the wavenumber axis, $\operatorname{Pack}$ interleaves the real and imaginary components, and positional encoding ($\operatorname{PE}$ in the figure) concatenates the normalized spectral grid coordinates before the packed channels. $\operatorname{SE}$ denotes squeeze-and-excitation.

During search, the three candidate convolutions process the encoded features as follows:
\begin{equation}
	\mathbf F_{\mathrm s}=
	\operatorname{ReLU}\!\left[
	\operatorname{BN}\!\left(
	\sum_{j=1}^{3}\alpha_{\ell,j}
	\operatorname{Conv}^{\mathrm{spec}}_j(\mathbf F_{\mathrm e})
	\right)\right].
	\label{eq:spectral_mixture}
\end{equation}
The candidate indices $j=1,2,3$ correspond to kernels of sizes $1\times1$, $3\times3$, and $5\times5$, respectively. Each candidate convolution has its own parameters. The normalized weights $\alpha_{\ell,1},\alpha_{\ell,2},\alpha_{\ell,3}$ are labeled $\alpha_1,\alpha_2,\alpha_3$ in Fig.~\ref{fig:overall}(c). In the discrete architecture, $\operatorname{Conv}^{\mathrm{spec}}_{\alpha_\ell^{\mathrm d}}(\mathbf F_{\mathrm e})$ replaces the weighted sum, with BN and ReLU applied in both cases. The inverse transform gives
\begin{equation}
	\mathbf F_{\mathrm i}=\operatorname{irFFT2}_{\mathrm{ortho}}\!\left[
	\operatorname{ifftshift}_x\!\left(\operatorname{Unpack}(\mathbf F_{\mathrm s})\right)\right].
	\label{eq:inverse_spectral_transform}
\end{equation}
Here, $\operatorname{Unpack}$ recombines the interleaved channels into a complex spectrum, and $\operatorname{ifftshift}_x$ undoes the shift along the wavenumber axis. The ST adds $\mathbf F_{\mathrm i}$ to $\mathbf F_{\mathrm p}$ and applies a spatial output projection.

\subsection{Joint Architecture Optimization}
\label{subsec:joint_search}

The spectral convolutions and interbranch connections are jointly optimized through differentiable architecture search~\cite{liu2019darts}. The trainable logits $\widetilde{\boldsymbol\alpha}$ and $\widetilde{\boldsymbol\beta}$ determine the normalized search weights $\boldsymbol\alpha$ and $\boldsymbol\beta$, respectively. The superscript $\mathrm d$ denotes the corresponding discrete choices.

\subsubsection{Spectral Kernel Selection}

The supernetwork contains 36 MFFC modules, each associated with three candidate spectral convolutions. For module $\ell$, the logits $\widetilde{\boldsymbol\alpha}_\ell\in\mathbb R^3$ are normalized using softmax to obtain the weights in Eq.~(\ref{eq:spectral_mixture}):
\begin{equation}
	\alpha_{\ell,j}=
	\frac{\exp(\widetilde{\alpha}_{\ell,j})}
	{\sum_{h=1}^{3}\exp(\widetilde{\alpha}_{\ell,h})}.
	\label{eq:spectral_softmax}
\end{equation}

\subsubsection{Interbranch Connection Selection}
\label{subsec:topology}

As illustrated in Fig.~\ref{fig:overall}(a), candidate connections in both directions are introduced after the third and sixth residual blocks, yielding four directed edges indexed by $e\in\{1,\ldots,4\}$. For edge $e$, $\widetilde{\boldsymbol\beta}_e=(\widetilde{\beta}_{e,0},\widetilde{\beta}_{e,1})\in\mathbb R^2$ contains the logits for the inactive and active states, respectively. The normalized weights are
\begin{equation}
	\boldsymbol\beta_e=\operatorname{softmax}(\widetilde{\boldsymbol\beta}_e).
	\label{eq:edge_probability}
\end{equation}
The label $\beta$ in Fig.~\ref{fig:overall}(a) denotes the active-state weight $\beta_{e,1}$ for the corresponding direction. For an edge from branch $u$ to branch $v$ at residual block $r\in\{3,6\}$, the exchange during search is
\begin{equation}
	\widetilde{\mathbf H}_v^{(r)}=\mathbf H_v^{(r)}
	+\beta_{e,1}\operatorname{BN}\!\left(
	\operatorname{Conv}_{1\times1}(\mathbf H_u^{(r)})\right).
	\label{eq:interbranch_connections}
\end{equation}
Both directions use the pre-exchange features $\mathbf H_A^{(r)}$ and $\mathbf H_B^{(r)}$. Each edge has its own projection parameters. In the discrete architecture, $\beta_e^{\mathrm d}\in\{0,1\}$ replaces $\beta_{e,1}$.

The network weights and architecture logits are jointly learned through bilevel optimization:
\begin{align}
	\min_{\widetilde{\boldsymbol\alpha},\widetilde{\boldsymbol\beta}}\quad&
	\mathcal L_{\mathrm{total}}(\mathbf W^*,\widetilde{\boldsymbol\alpha},
	\widetilde{\boldsymbol\beta};\mathcal D_A),
	\label{eq:bilevel_outer}\\
	\mathrm{s.t.}\quad&
	\mathbf W^*\in\arg\min_{\mathbf W}
	\mathcal L_{\mathrm{total}}(\mathbf W,\widetilde{\boldsymbol\alpha},
	\widetilde{\boldsymbol\beta};\mathcal D_W).
	\nonumber
\end{align}
Here, $\mathbf W^*$ denotes the optimal network weights for the given architecture logits. Both levels use the training objective in Section~\ref{subsec:loss_function}, evaluated on the disjoint weight and architecture optimization sets $\mathcal D_W$ and $\mathcal D_A$, respectively. The bilevel problem is approximated by alternating first-order updates of the network weights and architecture logits.

After architecture search, the discrete architecture is derived by selecting the spectral convolution and interbranch connection state with the highest architecture weight:
\begin{equation}
	\begin{aligned}
		\alpha_\ell^{\mathrm d}&=\arg\max_{j\in\{1,2,3\}}\alpha_{\ell,j},\\
		\beta_e^{\mathrm d}&=\arg\max_{j\in\{0,1\}}\beta_{e,j}.
	\end{aligned}
	\label{eq:architecture_export}
\end{equation}
Each MFFC module retains the selected spectral convolution, and each interbranch connection is retained if $\beta_e^{\mathrm d}=1$. The resulting discrete architecture is subsequently trained from scratch.

\subsection{Loss Function}
\label{subsec:loss_function}

\subsubsection{Spatial--Spectral Reconstruction Loss}

The subscript $\mathrm n$ denotes the network output scale defined in Section~\ref{subsubsec:implementation}. The spatial loss compares the two branch predictions $\widehat{\mathbf X}_{\mathrm{n,A}}$ and $\widehat{\mathbf X}_{\mathrm{n,B}}$ and the fused prediction $\widehat{\mathbf X}_{\mathrm n}$ with the reference $\mathbf X_{\mathrm n}$ on this scale. The Huber penalty is
\begin{equation}
	h_\delta(e)=\begin{cases}
		\frac12e^2,&|e|<\delta,\\
		\delta(|e|-\frac12\delta),&|e|\ge\delta,
	\end{cases}
	\label{eq:huber_penalty}
\end{equation}
where $\delta>0$ is the Huber threshold. The spatial loss as a function of the prediction is
\begin{equation}
	\begin{aligned}
		\mathcal L_{\mathrm{sp}}(\widehat{\mathbf X}_{\mathrm n})={}&
		\mathbb E\left[
		h_\delta\left(
		(\mathbf 1-\mathbf M)\odot(\widehat{\mathbf X}_{\mathrm n}-\mathbf X_{\mathrm n})\right)\right]\\
		&+\lambda_{\mathrm{obs}}\mathbb E\left[
		h_\delta\left(
		\mathbf M\odot(\widehat{\mathbf X}_{\mathrm n}-\mathbf X_{\mathrm n})\right)\right],
	\end{aligned}
	\label{eq:spatial_loss}
\end{equation}
where $\lambda_{\mathrm{obs}}$ controls the relative contribution of the observed traces, and $\mathbb E$ denotes the empirical mean over all elements in the batch.
The F--K magnitude term compares the fused prediction and the reference:
\begin{equation}
	\begin{aligned}
		\mathcal L_{\mathrm{FK}}=\mathbb E\bigl[
		\bigl|\, &|\operatorname{rFFT2}_{\mathrm{ortho}}(\widehat{\mathbf X}_{\mathrm n})|\\
		&-|\operatorname{rFFT2}_{\mathrm{ortho}}(\mathbf X_{\mathrm n})|\,\bigr|
		\bigr].
	\end{aligned}
	\label{eq:fk_magnitude_loss}
\end{equation}
The spatial--spectral reconstruction loss is
\begin{equation}
	\begin{aligned}
		\mathcal L_{\mathrm{rec}}={}&\lambda_{\mathrm b}
		\bigl[\mathcal L_{\mathrm{sp}}(\widehat{\mathbf X}_{\mathrm{n,A}})
		+\mathcal L_{\mathrm{sp}}(\widehat{\mathbf X}_{\mathrm{n,B}})\bigr]\\
		&+\lambda_{\mathrm f}\mathcal L_{\mathrm{sp}}(\widehat{\mathbf X}_{\mathrm n})
		+\lambda_{\mathrm{FK}}\mathcal L_{\mathrm{FK}},
	\end{aligned}
	\label{eq:rec_objective}
\end{equation}
where $\lambda_{\mathrm b}$, $\lambda_{\mathrm f}$, and $\lambda_{\mathrm{FK}}$ balance the branch-wise reconstruction, fused reconstruction, and spectral magnitude losses, respectively.

\subsubsection{Bilateral Coherence-Weighted Complex-Spectral Loss}

The samplewise and spectral magnitude terms in Eq.~(\ref{eq:rec_objective}) do not explicitly account for event geometry on either side of a gap. We use the observed traces on both sides to identify coherent spectral components and give their complex reconstruction errors greater weight within the gap.

To relate event geometry to spectral coherence, we approximate an event locally by a straight line. Its slope $\tau$ is the signed time delay per trace (s/trace). The waveform and temporal spectrum on trace $i$ are
\begin{equation}
	\begin{aligned}
		d_i(t)&\approx A_i\psi(t-\tau i),\\
		S_i(\omega)&\approx A_i\Psi(\omega)e^{-\mathrm i\omega\tau i},
	\end{aligned}
	\label{eq:local_seismic_event}
\end{equation}
where $t$ is time in seconds, $\omega$ is angular frequency in rad/s, $A_i$ is the amplitude coefficient, $\psi(t)$ is the seismic wavelet, and $\Psi(\omega)$ is its temporal spectrum. In Eq.~(\ref{eq:local_seismic_event}), the intertrace delay introduces a phase increment of $-\omega\tau$. When $2\pi k/n_x$ matches this increment modulo $2\pi$, the factor $e^{-2\pi\mathrm i ki/n_x}$ compensates for the phase shift, so the trace spectra add coherently.

For this loss, $\mathbf X$ denotes the clipped reference data and $\widehat{\mathbf X}$ denotes the fused prediction after inverse normalization (Section~\ref{subsubsec:implementation}). On each side $s\in\{\mathrm L,\mathrm R\}$, we select up to $N_b$ observed traces adjacent to the gap. Let $\mathcal V_s$ denote their indices and $n_s=|\mathcal V_s|$. We compute the one-sided spectrum $S_{s,i}(m,q)$ of $X_{i,t}/C_{\mathrm{clip}}$ in overlapping sine-windowed segments, where $C_{\mathrm{clip}}>0$ is the clipping threshold and $m$ and $q$ index time windows and frequency bins. We quantify signal strength by the mean spectral power $P_s$ and phase alignment by the normalized F--K coherence $c_s$,
\begin{align}
	P_s(m,q)&=\frac{1}{n_s}\sum_{i\in\mathcal V_s}|S_{s,i}(m,q)|^2,
	\label{eq:bilateral_single_power}\\
	c_s(k,m,q)&=
	\frac{\left|\sum_{i\in\mathcal V_s}S_{s,i}(m,q)e^{-2\pi\mathrm i ki/n_x}\right|^2}
	{n_s^2P_s(m,q)+\varepsilon},
	\label{eq:bilateral_normalized_coherence}
\end{align}
where $k\in\{0,\ldots,n_x-1\}$ indexes the spatial Fourier grid and $\varepsilon>0$ stabilizes the denominator. We set the spatial Fourier transform length to $n_x$, the total number of traces in the network input. Both sides thus share the same wavenumber grid, although only the $n_s$ observed traces on side $s$ contribute to its coherence estimate. The Cauchy--Schwarz inequality gives $0\leq c_s\leq1$.

Even random phases can yield nonzero coherence over a finite number of traces. For independent uniform phases and fixed magnitudes, the expected numerator in Eq.~(\ref{eq:bilateral_normalized_coherence}) is $n_sP_s$, giving a baseline of approximately $1/n_s$ when $n_s^2P_s\gg\varepsilon$. Moreover, low-power components can exhibit high coherence. To account for both effects, we define a power scale $\eta_s$ and a weight $w_s$ for each side.
\begin{align}
	\eta_s&=\xi\operatorname{Quantile}_\nu\!\left(
	\bigl(P_s(m,q)\bigr)_{m,\,q>0}\right),
	\label{eq:bilateral_energy_threshold}\\
	w_s(k,m,q)&=
	\operatorname{clip}_{[0,1]}\!\left(
	\frac{c_s(k,m,q)-1/n_s}{1-1/n_s}\right)\nonumber\\
	&\quad{}\times\frac{P_s(m,q)}{P_s(m,q)+\eta_s+\varepsilon}.
	\label{eq:bilateral_single_weight}
\end{align}
In Eq.~(\ref{eq:bilateral_energy_threshold}), $\operatorname{Quantile}_\nu$ is the $\nu$-quantile over all time windows and positive-frequency bins. Multiplying this quantile by $\xi$ sets the power scale relative to the local power distribution. The first factor in Eq.~(\ref{eq:bilateral_single_weight}) suppresses coherence at or below the random-phase baseline and rescales the excess to $[0,1]$. The second attenuates components with low power relative to $\eta_s$.

\begin{algorithm}[!t]
	\caption{Training Procedure of FFusion-ASNet}
	\label{alg:ffusion_training}
	\begin{algorithmic}[1]
		\REQUIRE Weight optimization set $\mathcal D_W$, architecture optimization set $\mathcal D_A$, model selection set $\mathcal D_S$, warm-up epochs $E_w$, total search epochs $E_s$ (including warm-up), and retraining epochs $E_r$.
		\ENSURE Selected architecture $(\boldsymbol\alpha^{\mathrm d},\boldsymbol\beta^{\mathrm d})$ and trained weights $\mathbf W_{\mathrm{final}}$.

		\STATE \textbf{Stage I: Architecture Search}
		\STATE Initialize the supernetwork weights $\mathbf W$.
		\STATE Initialize $\widetilde{\boldsymbol\alpha}$ and $\widetilde{\boldsymbol\beta}$ to give equal normalized weights to the candidates within each choice.
		\STATE Calibrate $\lambda_{\mathrm{bil}}$ using gradient magnitudes on $\mathcal D_W$.
		\FOR{$n=1,\ldots,E_s$}
		\FOR{each minibatch from $\mathcal D_W$}
		\IF{$n>E_w$}
		\STATE Sample a minibatch from $\mathcal D_A$.
		\STATE Update $\widetilde{\boldsymbol\alpha},\widetilde{\boldsymbol\beta}$ using Eq.~(\ref{eq:total_objective}) with fixed network weights and BN statistics.
		\ENDIF
		\STATE Update $\mathbf W$ using Eq.~(\ref{eq:total_objective}) with fixed architecture logits.
		\ENDFOR
		\ENDFOR

		\STATE \textbf{Stage II: Architecture Derivation}
		\STATE Use Eq.~(\ref{eq:architecture_export}) to select the highest-weight option for each MFFC module and candidate edge, yielding $(\boldsymbol\alpha^{\mathrm d},\boldsymbol\beta^{\mathrm d})$.
		\STATE Construct the selected discrete architecture and reinitialize $\mathbf W$.

		\STATE \textbf{Stage III: Retraining}
		\FOR{$n=1,\ldots,E_r$}
		\FOR{each minibatch from $\mathcal D_W$}
		\STATE Update $\mathbf W$ using Eq.~(\ref{eq:total_objective}) with the architecture fixed.
		\ENDFOR
		\STATE Record the missing-trace MSE on $\mathcal D_S$.
		\ENDFOR
		\STATE Set $\mathbf W_{\mathrm{final}}$ to the final-epoch weights or the weights with the lowest validation MSE, as specified by the experimental protocol.
		\RETURN $(\boldsymbol\alpha^{\mathrm d},\boldsymbol\beta^{\mathrm d},\mathbf W_{\mathrm{final}})$.
	\end{algorithmic}
\end{algorithm}

A spectral component observed on only one side may belong to an event that ends within the gap. Averaging the two weights would allow strong support on one side to compensate for weak support on the other. To assign high weights only to components supported on both sides at the same $(k,m,q)$, we take the pointwise minimum
\begin{equation}
	\Gamma(k,m,q)=\min\{w_{\mathrm L}(k,m,q),w_{\mathrm R}(k,m,q)\}.
	\label{eq:bilateral_coherence_weight}
\end{equation}
This rule can also downweight a continuous event if its slope changes substantially across the gap. We set $\Gamma=0$ when $q=0$ or when either side has fewer than $N_{\min}>1$ observed traces.

The observed traces determine $\Gamma$ in Eq.~(\ref{eq:bilateral_coherence_weight}). To restrict the penalty to the missing traces, we form the scaled amplitude residual $(\mathbf 1-\mathbf M)\odot(\widehat{\mathbf X}-\mathbf X)/C_{\mathrm{clip}}$. We apply temporal and spatial sine windows and compute its complex spectrum $R(k,m,q)$ on the same grid as $\Gamma$. The bilateral coherence-weighted loss is
\begin{equation}
	\mathcal L_{\mathrm{bil}}=\mathbb E\!\left[\Gamma(k,m,q)|R(k,m,q)|^2\right].
	\label{eq:bilateral_loss}
\end{equation}
To see how Eq.~(\ref{eq:bilateral_loss}) complements the magnitude loss in Eq.~(\ref{eq:fk_magnitude_loss}), let $(\widehat\rho,\widehat\phi)$ and $(\rho,\phi)$ denote the predicted and reference spectral magnitudes and phases at $(k,m,q)$ after identical masking, scaling, and windowing. By linearity, $R=\widehat\rho e^{\mathrm i\widehat\phi}-\rho e^{\mathrm i\phi}$. Expanding the squared magnitude gives
\begin{equation}
	|R|^2=(\widehat\rho-\rho)^2
	+2\widehat\rho\rho\left[1-\cos(\widehat\phi-\phi)\right].
	\label{eq:bilateral_amp_phase}
\end{equation}

The first term in Eq.~(\ref{eq:bilateral_amp_phase}) measures squared magnitude error. The second penalizes phase differences in proportion to the product of the two magnitudes. Thus, even when the magnitudes match and are nonzero, Eq.~(\ref{eq:bilateral_loss}) penalizes phase errors wherever $\Gamma>0$, making the loss sensitive to errors in event timing within the gap.

We combine this local complex-spectral constraint with the samplewise and full-window magnitude terms in Eq.~(\ref{eq:rec_objective}) to obtain the training objective
\begin{equation}
	\mathcal L_{\mathrm{total}}=\mathcal L_{\mathrm{rec}}+\lambda_{\mathrm{bil}}\mathcal L_{\mathrm{bil}},
	\label{eq:total_objective}
\end{equation}
where $\lambda_{\mathrm{bil}}$ balances the two loss terms. Algorithm~\ref{alg:ffusion_training} summarizes architecture search and retraining.

\begin{table*}[!tp]
	\centering
	\caption{Acquisition characteristics and experimental configurations of the three seismic datasets. Nominal gap ratios are expressed as percentages of the input window width in traces.}
	\label{tab:datasets}
	\begin{tabular}{lccc}
		\hline
		Property & SEG C3 & MAVO Line 12 & Netherlands F3 \\
		\hline
		Data type & Synthetic prestack & Marine field prestack & Marine field 3-D \\
		Array dimensions used & $45\times201\times201\times625$ & $1001\times120\times1500$ & $601\times951\times462$ \\
		Temporal sampling interval & 8 ms & 4 ms & 4 ms \\
		Spatial sampling interval & $20\times20$ m & 25 m & $25\times25$ m \\
		Network patch size & $128\times128$ & $112\times256$ & $128\times256$ \\
		Test units & 5 shots & 79 shots & 80 inlines \\
		Full-section test cases & 50 receiver-line sections & 79 shot gathers & 80 inline sections \\
		Nominal gap ratios (full sections) & 30\%, 50\% & 30\%, 50\% & 30\%, 50\% \\
		Nominal gap ratios (patch results) & 10\%, 30\%, 50\%, 70\% & 10\%, 30\%, 50\%, 70\% & -- \\
		Gap widths in traces (30\% / 50\%) & 38 / 64 & 33 / 56 & 38 / 64 \\
		\hline
	\end{tabular}
\end{table*}

\begin{table*}[!t]
	\centering
	\caption{Data partition and patch allocation for network-weight optimization, architecture optimization, model selection, and testing. All index ranges are zero-based and half-open. Unallocated intervals between adjacent subsets of MAVO and F3 serve as spatial buffers.}
	\label{tab:data_partition}
	\begin{tabular}{llcccc}
		\toprule
		Dataset & Property & $\mathcal D_W$ & $\mathcal D_A$ & $\mathcal D_S$ & $\mathcal D_T$ \\
		\midrule
		\multirow{4}{*}{SEG C3}
		& Shot indices & $[0,28)$ & $[28,34)$ & $[34,40)$ & $[40,45)$ \\
		& Number of shots & 28 & 6 & 6 & 5 \\
		& Number of patches & 21,000 & 2,100 & 1,620 & 1,350 \\
		& Patches monitored per epoch & -- & -- & 510 & -- \\
		\midrule
		\multirow{4}{*}{MAVO}
		& Shot indices & $[0,520)$ & $[584,714)$ & $[778,858)$ & $[922,1001)$ \\
		& Number of shots & 520 & 130 & 80 & 79 \\
		& Number of patches & 21,000 & 2,100 & 1,760 & 1,738 \\
		& Patches monitored per epoch & -- & -- & 480 & -- \\
		\midrule
		\multirow{4}{*}{F3}
		& Inline indices & $[0,300)$ & $[332,407)$ & $[439,489)$ & $[521,601)$ \\
		& Number of inlines & 300 & 75 & 50 & 80 \\
		& Number of patches & 21,000 & 2,100 & 2,100 & 3,360 \\
		& Patches monitored per epoch & -- & -- & 500 & -- \\
		\bottomrule
	\end{tabular}
\end{table*}

\section{Experiments}
\label{sec:experiments}

We evaluate FFusion-ASNet on one synthetic and two field seismic datasets against five deep-learning-based interpolation methods. Full-section reconstruction is performed on SEG C3, MAVO, and Netherlands F3 at nominal missing ratios of 30\% and 50\%. Additional patch-level experiments on SEG C3 and MAVO examine the effect of gap width and position at four missing ratios. Reconstruction accuracy, waveform fidelity, and spectral characteristics are assessed in the following experiments.

\subsection{Datasets}
\label{subsec:datasets}

For SEG C3, we extract two-dimensional receiver-line sections from synthetic shot gathers of the SEG/EAGE 3-D salt model (Phase C), using ten sections per test shot. For the two North Sea field datasets, we use prestack shot gathers from Mobil AVO Viking Graben Line 12 (MAVO) and inline sections from the Netherlands F3 volume available through the dGB Open Seismic Repository. Table~\ref{tab:datasets} summarizes the acquisition and test settings. All array indices are zero-based.

\subsection{Experimental Settings}
\label{subsec:experimental_settings}

\subsubsection{Data Partition and Baseline Methods}

Before extracting patches, we split each dataset by shot or inline into four disjoint sets for network-weight optimization ($\mathcal D_W$), architecture optimization ($\mathcal D_A$), model selection ($\mathcal D_S$), and testing ($\mathcal D_T$), as shown in Table~\ref{tab:data_partition}. We leave 64 shots between adjacent subsets in MAVO and 32 inlines in F3 to reduce spatial correlations. We construct $\mathcal D_W$ by screening patches for variance on SEG C3 and MAVO and by stratified sampling based on inline index and variance on F3.

We compare FFusion-ASNet with five deep-learning-based reconstruction methods: FFC, U-Net, U-Net++, MSEA-Net, and WRDL-local. The FFC baseline adapts fast Fourier convolution \cite{LuFFC2020} to seismic data interpolation and provides a comparison with Fourier-domain feature processing. Our U-Net~\cite{ronneberger_UNet2015} implementation uses residual blocks with 16, 32, 64, and 128 channels in the encoder and has 515,617 parameters. U-Net++~\cite{ZhouUnet++2018} uses nested skip connections. MSEA-Net \cite{chengSeismicDataReconstruction2023} uses multiscale enhanced attention to extract seismic features. WRDL-local is our local variant of wavelet-based residual deep learning~\cite{liu_Seismic2022}. It combines Haar wavelet transforms with convolutional residual blocks in an encoder--decoder architecture. FFusion-ASNet and the five baselines use the same training set $\mathcal D_W$ and the same test cases and masks for each evaluation setting.

\subsubsection{Implementation Details}
\label{subsubsec:implementation}

We apply the sampling model in Eq.~(\ref{eq:masked_input}) to patches of $n_x$ traces and $n_t$ time samples (Table~\ref{tab:datasets}). We clip amplitudes symmetrically at $\pm C_{\mathrm{clip}}$, where the clipping threshold is estimated once per dataset from the training data.

FFusion-ASNet, all five baselines, and all ablation variants use the same patchwise normalization. We estimate the scale of the signed logarithmic transform separately for each patch. During training, we estimate it from the complete clipped patch before masking and use it for both the masked input $\mathbf Y_{\mathrm n}$ and the reference $\mathbf X_{\mathrm n}$. During validation and testing, we estimate it from observed samples alone ($M_{i,t}=1$). Missing samples map from zero to 0.5. We invert the transform using the scale of the corresponding input patch before computing test metrics or merging overlapping predictions. For FFusion-ASNet, this inverse transform also gives $\widehat{\mathbf X}$ for the bilateral loss.

For each training patch in $\mathcal D_W$, we draw the missing ratio uniformly from 30\% to 50\% and mask a randomly positioned gap of consecutive traces, rounding the gap width down to a whole number of traces. For architecture updates on $\mathcal D_A$, we balance each minibatch across four combinations of gap width (30\% or 50\%) and position (near the center or near an edge).

For each dataset, architecture search runs for $E_s=30$ epochs, including $E_w=5$ warm-up epochs (Algorithm~\ref{alg:ffusion_training}). We train the selected architecture and each baseline from scratch for $E_r=70$ epochs. We optimize the network weights using Adam with a cosine annealing schedule that decreases the learning rate from $10^{-3}$ to $10^{-5}$. We monitor MSE over missing samples on $\mathcal D_S$. For MAVO, we prespecify the checkpoint for the main comparison and select each ablation variant by its lowest validation MSE.

The Huber threshold is set to $\delta=0.5$, and the loss weights $\lambda_{\mathrm{obs}}$, $\lambda_{\mathrm b}$, $\lambda_{\mathrm f}$, and $\lambda_{\mathrm{FK}}$ are set to 0.1, 0.5, 1.5, and 0.1, respectively. For the bilateral coherence-weighted complex-spectral loss, up to $N_b=16$ adjacent observed traces are selected on each side of the gap, with a minimum of $N_{\min}=8$ traces required on each side. The local temporal spectra are computed using a 64-sample sine window with a stride of 32 samples, including an end-aligned window. The power threshold parameters are set to $\xi=0.01$ and $\nu=0.9$, and the numerical stabilizer is set to $\varepsilon=10^{-12}$. The weight $\lambda_{\mathrm{bil}}$ is calibrated using gradient magnitudes on $\mathcal D_W$.

For full-section reconstruction, we place a single contiguous gap at the center of each test section. We specify the nominal gap width as a fraction of the patch width $n_x$. Algorithm~\ref{alg:ffusion_inference} applies the mapping in Eq.~(\ref{eq:reconstruction_mapping}) to patches with 50\% temporal overlap and combines their predictions by Hann-weighted averaging.

\begin{algorithm}[!t]
	\caption{Full-Section Inference with FFusion-ASNet}
	\label{alg:ffusion_inference}
	\begin{algorithmic}[1]
		\REQUIRE Clipped seismic section $\mathbf Y_{\mathrm{sec}}$ with missing traces, sampling mask $\mathbf M_{\mathrm{sec}}$, trained FFusion-ASNet, patch size, and overlap.
		\ENSURE Reconstructed seismic section $\widehat{\mathbf X}_{\mathrm{sec}}$ in seismic amplitude units.

		\STATE Extract overlapping patches $\mathbf Y$ and corresponding masks $\mathbf M$ from $\mathbf Y_{\mathrm{sec}}$ and $\mathbf M_{\mathrm{sec}}$ over the gap and adjacent observed traces.
		\FOR{each pair $(\mathbf Y,\mathbf M)$}
		\STATE Estimate the logarithmic scale from samples with $M_{i,t}=1$.
		\STATE Transform $\mathbf Y$ to obtain $\mathbf Y_{\mathrm n}$.
		\STATE Apply the trained network to $\mathbf Y_{\mathrm n}$ to obtain $\widehat{\mathbf X}_{\mathrm n}$.
		\STATE Invert the transform with the same patch scale to recover $\widehat{\mathbf X}$ in seismic amplitude units.
		\ENDFOR
		\STATE Merge the reconstructed patches using Hann-weighted averaging to obtain $\widehat{\mathbf X}_{\mathrm{sec}}$.
		\STATE Restore the observed traces from $\mathbf Y_{\mathrm{sec}}$ using $\mathbf M_{\mathrm{sec}}$.
		\RETURN $\widehat{\mathbf X}_{\mathrm{sec}}$.
	\end{algorithmic}
\end{algorithm}

\begin{table*}[!tp]
	\centering
	\caption{Full-section interpolation results within missing regions. SNR is expressed in dB. MSE and core MSE values are divided by $1$, $10^2$, and $10^6$ for SEG C3, MAVO, and F3, respectively. The best and second-best results are indicated in bold and underlined, respectively.}
	\label{tab:section_snr_summary}
	\small
	\setlength{\tabcolsep}{7pt}
	\renewcommand{\arraystretch}{1.15}
	\begin{tabular}{llrrrrrr}
		\toprule
		\multirow{2}{*}{Dataset} & \multirow{2}{*}{Method}
		& \multicolumn{3}{c}{30\% gap}
		& \multicolumn{3}{c}{50\% gap} \\
		\cmidrule(lr){3-5} \cmidrule(lr){6-8}
		& & SNR $\uparrow$ & MSE $\downarrow$ & Core MSE $\downarrow$
		& SNR $\uparrow$ & MSE $\downarrow$ & Core MSE $\downarrow$ \\
		\midrule
		\multirow{6}{*}{SEG C3}
		& FFC
		& \underline{2.955} & \underline{30.664} & \underline{41.479}
		& \underline{1.553} & \underline{40.592} & \underline{56.698} \\
		& U-Net
		& 2.296 & 35.688 & 50.906
		& 1.202 & 44.007 & 60.567 \\
		& U-Net++
		& 2.061 & 37.671 & 55.817
		& 1.030 & 45.783 & 60.887 \\
		& MSEA-Net
		& 1.331 & 44.563 & 61.642
		& 0.698 & 49.421 & 60.887 \\
		& WRDL-local
		& 1.344 & 44.429 & 58.470
		& 0.783 & 48.461 & 60.717 \\
		& FFusion-ASNet
		& \textbf{6.770} & \textbf{12.736} & \textbf{17.482}
		& \textbf{4.981} & \textbf{18.436} & \textbf{26.236} \\
		\midrule
		\multirow{6}{*}{MAVO}
		& FFC
		& \underline{1.817} & \underline{2.242} & \underline{2.487}
		& \underline{0.876} & \underline{2.166} & \underline{2.971} \\
		& U-Net
		& 1.672 & 2.318 & 2.782
		& 0.584 & 2.317 & 3.304 \\
		& U-Net++
		& 0.702 & 2.898 & 3.504
		& 0.336 & 2.453 & 3.555 \\
		& MSEA-Net
		& 0.981 & 2.718 & 3.202
		& 0.548 & 2.336 & 3.292 \\
		& WRDL-local
		& 0.387 & 3.116 & 3.420
		& 0.209 & 2.526 & 3.551 \\
		& FFusion-ASNet
		& \textbf{2.977} & \textbf{1.717} & \textbf{1.655}
		& \textbf{1.855} & \textbf{1.729} & \textbf{2.052} \\
		\midrule
		\multirow{6}{*}{F3}
		& FFC
		& 1.793 & 3.379 & 3.944
		& 1.240 & 3.819 & 4.389 \\
		& U-Net
		& 1.784 & 3.386 & 4.016
		& 1.062 & 3.979 & 4.649 \\
		& U-Net++
		& 1.872 & 3.318 & 3.941
		& 1.086 & 3.957 & 4.722 \\
		& MSEA-Net
		& \underline{1.912} & \underline{3.288} & \underline{3.857}
		& \underline{1.307} & \underline{3.761} & \underline{4.345} \\
		& WRDL-local
		& 1.795 & 3.377 & 3.995
		& 1.092 & 3.952 & 4.622 \\
		& FFusion-ASNet
		& \textbf{2.049} & \textbf{3.185} & \textbf{3.594}
		& \textbf{1.355} & \textbf{3.720} & \textbf{4.174} \\
		\bottomrule
	\end{tabular}
\end{table*}

\subsubsection{Evaluation Metrics}
\label{subsubsec:evaluation_metrics}

Reconstruction accuracy is evaluated using the mean squared error (MSE) and signal-to-noise ratio (SNR). The test MSE is computed in squared seismic amplitude units over the evaluation region $\Omega$, using the clipped reference and the inverse-normalized prediction:
\begin{equation}
	\mathrm{MSE}_{\Omega}=\frac{1}{|\Omega|}\sum_{(i,t)\in\Omega}(\widehat X_{i,t}-X_{i,t})^2.
	\label{eq:exp_mse}
\end{equation}
The SNR in decibels is computed as
\begin{equation}
\mathrm{SNR}_{\Omega}=10\log_{10}\left(
\frac{\sum_{(i,t)\in\Omega}X_{i,t}^2}
     {\sum_{(i,t)\in\Omega}(\widehat X_{i,t}-X_{i,t})^2}
\right).
\label{eq:exp_snr}
\end{equation}
For full-section evaluation, $\Omega$ contains all missing samples across the held-out sections at a given gap width. The pooled SNR uses the ratio of the accumulated reference energy to the accumulated squared error. The pooled MSE divides the accumulated squared error by the number of missing samples.

We also report core MSE to measure reconstruction error in the gap interior. For a gap of $L$ consecutive missing traces, the core excludes the outermost $\lfloor L/4\rfloor$ traces on each side. It therefore spans the central $L-2\lfloor L/4\rfloor$ traces. Core MSE applies Eq.~(\ref{eq:exp_mse}) to all time samples on these traces and pools them over the evaluated sections or patches.

For the SEG C3 and MAVO patch tests, we pool the clipped reference energy and squared error over all missing samples across test patches and all three gap positions. We compute one SNR per method, dataset, and nominal missing ratio using Eq.~(\ref{eq:exp_snr}).

\begin{figure*}[!tp]
	\centering
	\includegraphics[width=0.98\linewidth]{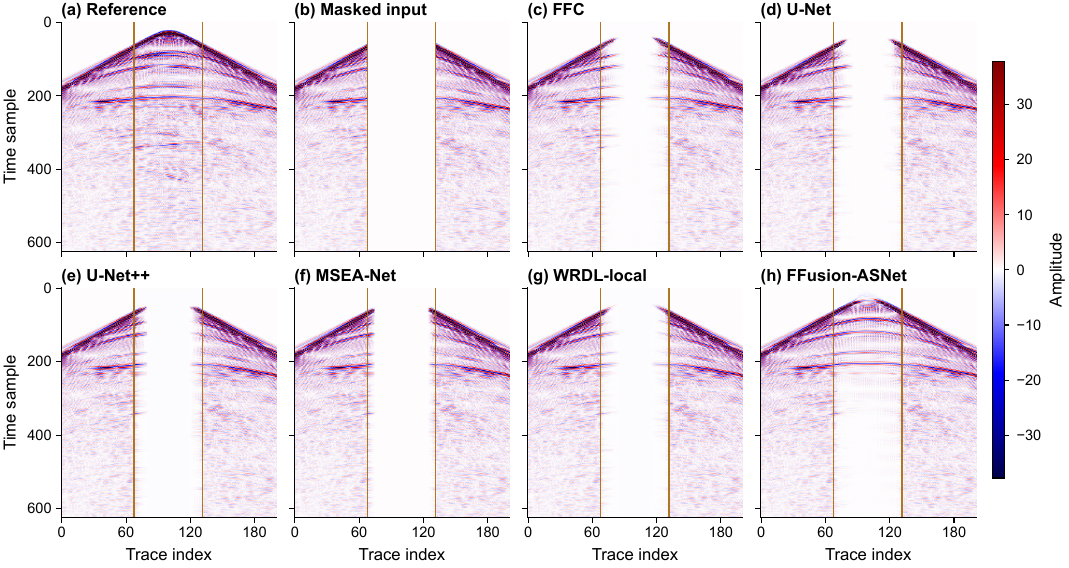}
	\caption{Full-section reconstruction of SEG C3 synthetic shot 42, receiver line 111. The vertical lines delimit the missing traces (68--131, zero-based), which span 50\% of the model window and 31.8\% of the section. Panels (a) and (b) show the clipped reference and masked input. Panels (c)--(h) show FFC, U-Net, U-Net++, MSEA-Net, WRDL-local, and FFusion-ASNet, respectively. The reconstructed patches are stitched in amplitude units and the observed traces are reinstated. All panels use a common linear scale of $\pm 37.8$.}
	\label{fig:exp_segc3_recon}
\end{figure*}

\begin{figure*}[!tp]
	\centering
	\includegraphics[width=0.98\linewidth]{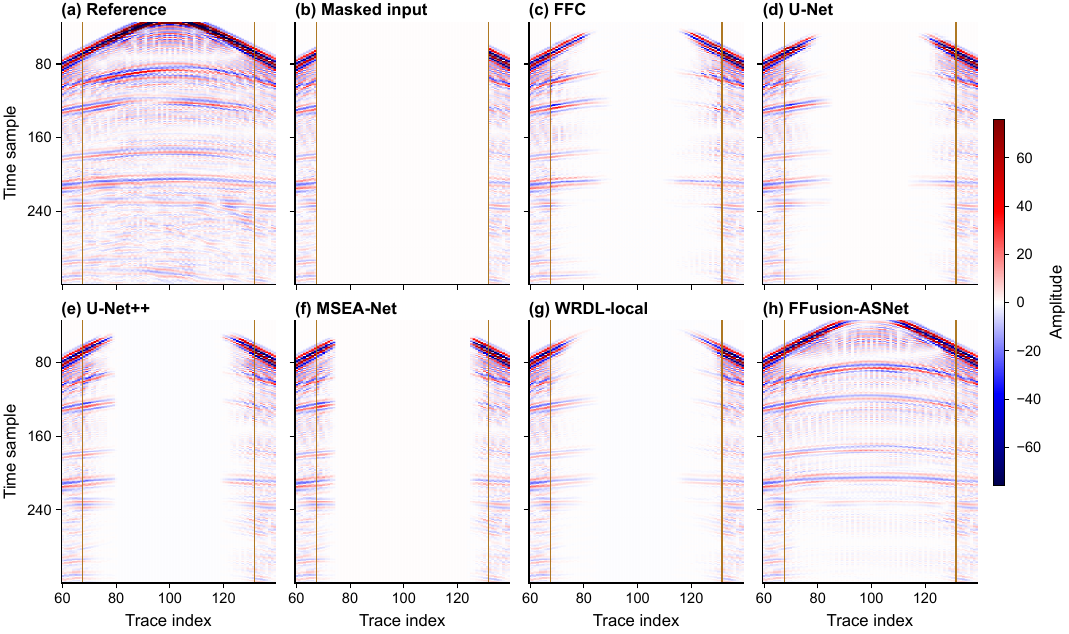}
	\caption{Enlarged reconstruction results for SEG C3 synthetic shot 42, receiver line 111. The panels show traces 60--139 and time samples 35--319 from Fig.~\ref{fig:exp_segc3_recon}, with the same panel order and a common amplitude scale of $\pm 75.9$.}
	\label{fig:exp_segc3_detail}
\end{figure*}

\begin{figure*}[!tp]
	\centering
	\includegraphics[width=0.98\linewidth]{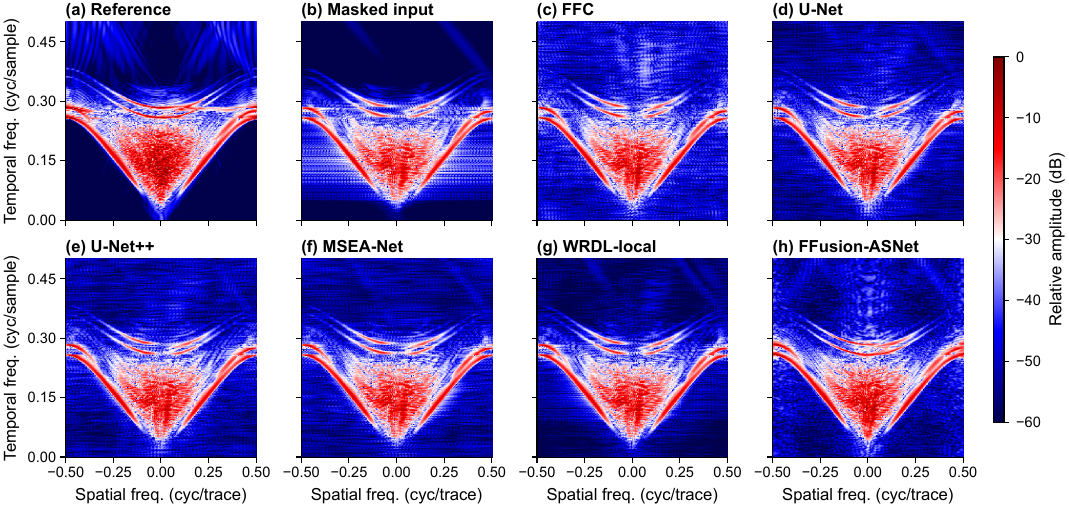}
	\caption{Frequency--wavenumber spectra for receiver line 111 of SEG C3 synthetic shot 42 with the 64-trace gap shown in Fig.~\ref{fig:exp_segc3_recon}. Panels show the magnitude spectra of (a) the clipped reference, (b) the masked input, and (c)--(h) the reconstructed sections with observed traces reinstated. The spatial and temporal axes are tapered with a separable Hann window before the Fourier transform. All panels use a logarithmic amplitude scale relative to the reference spectral peak, with a display floor of $-60$~dB. Panels (c)--(h) correspond to FFC, U-Net, U-Net++, MSEA-Net, WRDL-local, and FFusion-ASNet, respectively.}
	\label{fig:exp_segc3_fk}
\end{figure*}

\subsection{Reconstruction Results}
\label{subsec:reconstruction_results}

Table~\ref{tab:section_snr_summary} reports pooled SNR, MSE, and core MSE for the six methods under the two full-section gap settings. FFusion-ASNet attains the highest SNR and lowest MSE and core MSE in each dataset and gap setting. The examples below complement these pooled results through trace--time and F--K comparisons.

\begin{figure*}[!tp]
	\centering
	\includegraphics[width=0.98\linewidth]{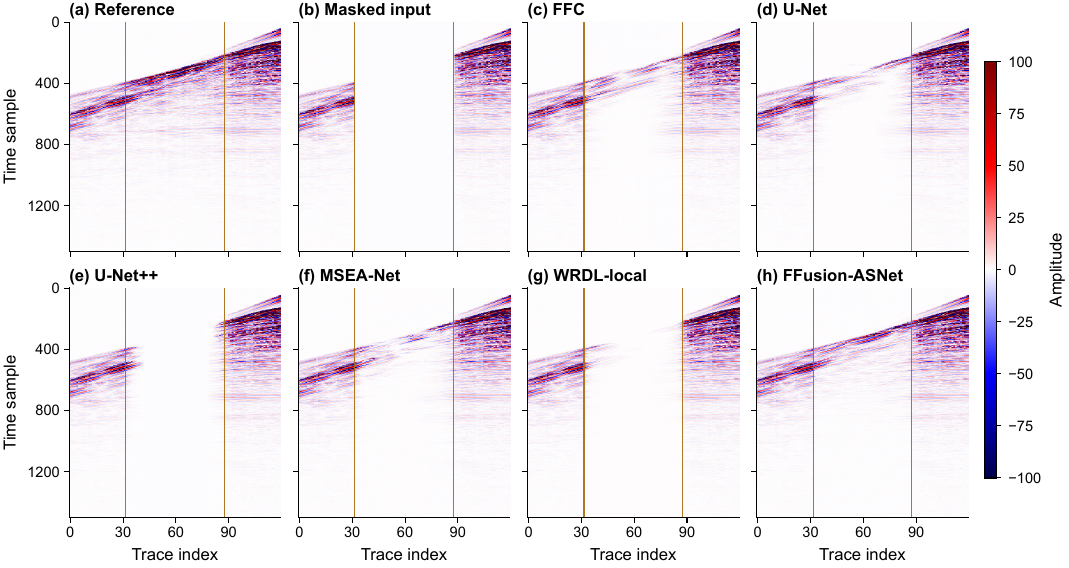}
	\caption{Full-section reconstruction of MAVO shot 961 (field record 964). The vertical lines delimit the missing traces (32--87, zero-based), which span 50\% of the model window and 46.7\% of the section. Panels (a) and (b) show the clipped reference and masked input. Panels (c)--(h) show FFC, U-Net, U-Net++, MSEA-Net, WRDL-local, and FFusion-ASNet, respectively. The reconstructed patches are stitched in amplitude units and the observed traces are reinstated. All panels use a common linear scale of $\pm 100$.}
	\label{fig:exp_mavo_recon}
\end{figure*}

\begin{figure*}[!tp]
	\centering
	\includegraphics[width=0.98\linewidth]{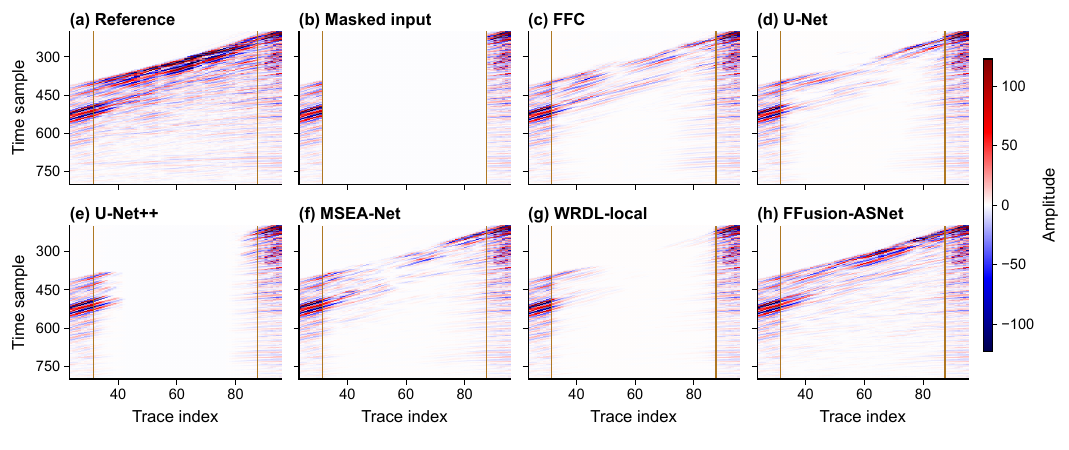}
	\caption{Enlarged reconstruction results for MAVO shot 961 (field record 964). The panels show traces 24--95 and time samples 200--799 from Fig.~\ref{fig:exp_mavo_recon}, with the same panel order and a common amplitude scale of $\pm 123$.}
	\label{fig:exp_mavo_detail}
\end{figure*}

\begin{figure*}[!tp]
	\centering
	\includegraphics[width=0.98\linewidth]{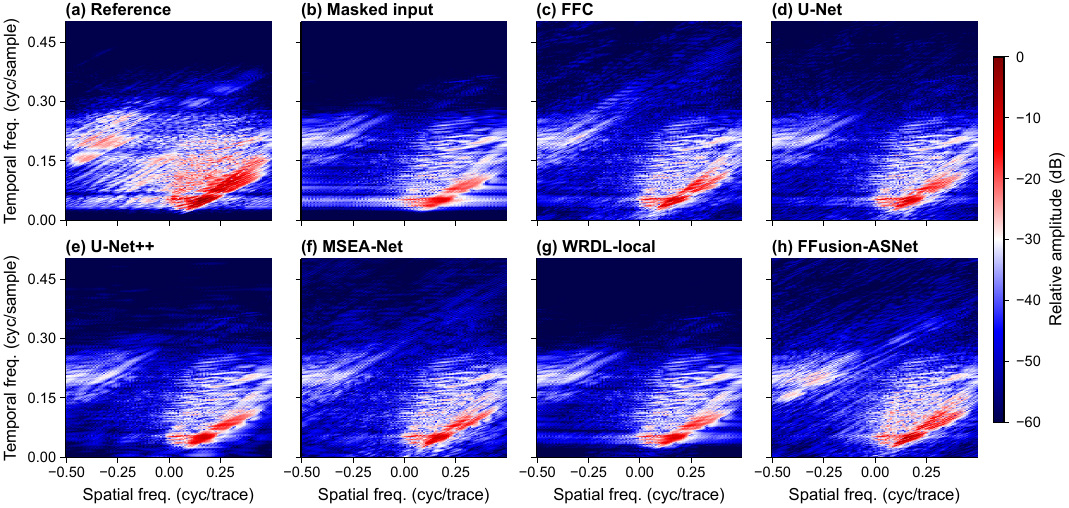}
	\caption{Frequency--wavenumber spectra for MAVO field shot 961 (field record 964) with the 56-trace gap shown in Fig.~\ref{fig:exp_mavo_recon}. Panels show the magnitude spectra of (a) the clipped reference, (b) the masked input, and (c)--(h) the reconstructed sections with observed traces reinstated. The spatial and temporal axes are tapered with a separable Hann window before the Fourier transform. All panels use a logarithmic amplitude scale relative to the reference spectral peak, with a display floor of $-60$~dB. Panels (c)--(h) correspond to FFC, U-Net, U-Net++, MSEA-Net, WRDL-local, and FFusion-ASNet, respectively.}
	\label{fig:exp_mavo_fk}
\end{figure*}

\subsubsection{Synthetic Data Experiments}

On SEG C3 shot 42, the curved arrivals on receiver line 111 provide a direct test of event continuity across the 64 missing traces in Fig.~\ref{fig:exp_segc3_recon}. In the reference (a), several early arrivals can be followed from the left flank through their apices to the right flank. In (c)--(g), the arrivals extend inward from the observed flanks but most reconstructions leave a visible break near the center. In (h), several curved arrivals in the first 2~s can be traced across the full gap. The enlarged view in Fig.~\ref{fig:exp_segc3_detail} shows attenuation of the weaker late arrivals. Fig.~\ref{fig:exp_segc3_fk} shows the corresponding full-section F--K magnitude spectra.

Across the 50 test sections, FFusion-ASNet achieves pooled SNRs of 6.770 and 4.981 dB at the two principal missing ratios, respectively, ranking first in both cases. Relative to FFC, the strongest comparison method in both full-section settings, these values correspond to gains of 3.816 and 3.428 dB, respectively. The corresponding MSE reductions are 58.46\% and 54.58\%, and the core MSE reductions are 57.85\% and 53.73\%. The patch-level results further show a consistent advantage across the four tested gap widths.

\begin{figure*}[!tp]
	\centering
	\includegraphics[width=0.98\linewidth]{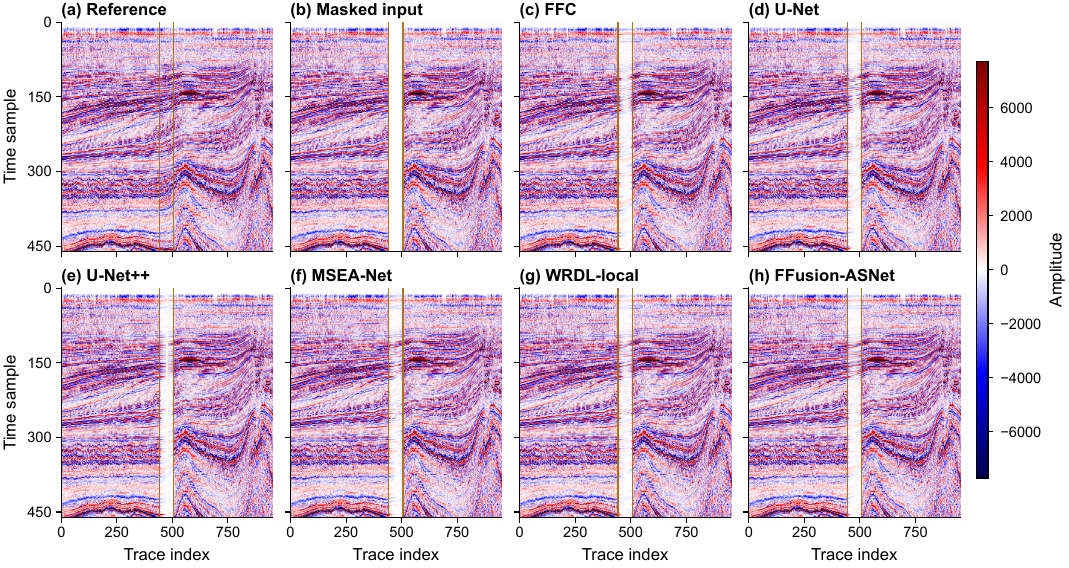}
	\caption{Full-section reconstruction of F3 inline 660 (array index 560). The vertical lines delimit the missing traces (443--506, zero-based), which span 50\% of the model window and 6.7\% of the section. Panels (a) and (b) show the clipped reference and masked input. Panels (c)--(h) show FFC, U-Net, U-Net++, MSEA-Net, WRDL-local, and FFusion-ASNet, respectively. The reconstructed patches are stitched in amplitude units and the observed traces are reinstated. All panels use a common linear scale of $\pm 7.71\times10^3$.}
	\label{fig:exp_f3_recon}
\end{figure*}

\begin{figure*}[!tp]
	\centering
	\includegraphics[width=0.98\linewidth]{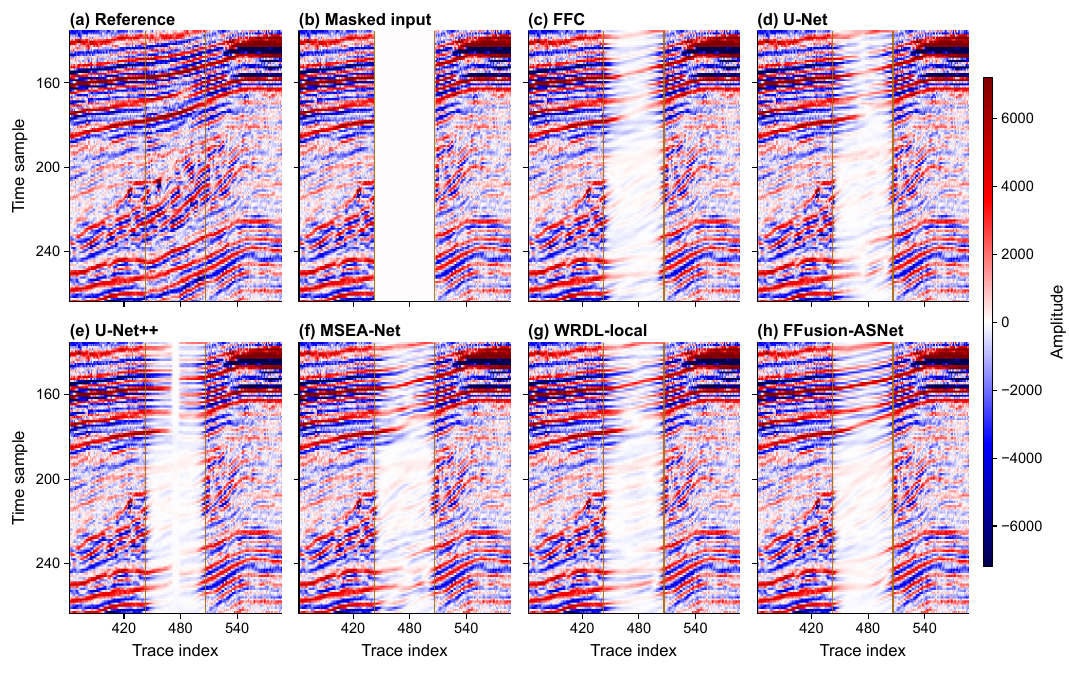}
	\caption{Enlarged reconstruction results for F3 inline 660 (array index 560). The panels show traces 363--586 and time samples 136--263 from Fig.~\ref{fig:exp_f3_recon}, with the same panel order and a common amplitude scale of $\pm 7.20\times10^3$.}
	\label{fig:exp_f3_detail}
\end{figure*}

\begin{figure*}[!tp]
	\centering
	\includegraphics[width=0.98\linewidth]{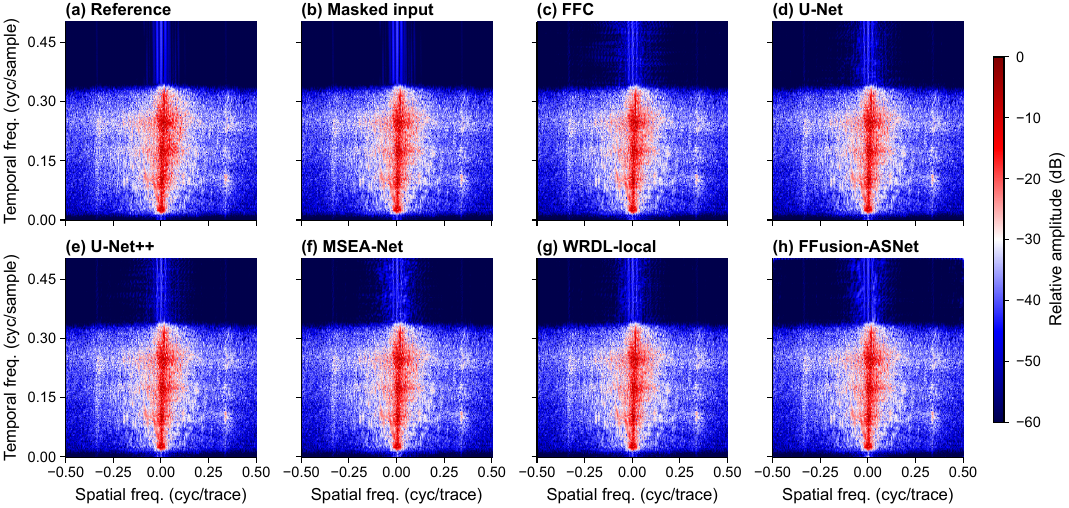}
	\caption{Frequency--wavenumber spectra for F3 survey inline 660 (array index 560) with the 64-trace gap shown in Fig.~\ref{fig:exp_f3_recon}. Panels show the magnitude spectra of (a) the clipped reference, (b) the masked input, and (c)--(h) the reconstructed sections with observed traces reinstated. The spatial and temporal axes are tapered with a separable Hann window before the Fourier transform. All panels use a logarithmic amplitude scale relative to the reference spectral peak, with a display floor of $-60$~dB. Panels (c)--(h) correspond to FFC, U-Net, U-Net++, MSEA-Net, WRDL-local, and FFusion-ASNet, respectively.}
	\label{fig:exp_f3_fk}
\end{figure*}

\begin{figure*}[!tp]
	\centering
	\includegraphics[width=0.98\linewidth]{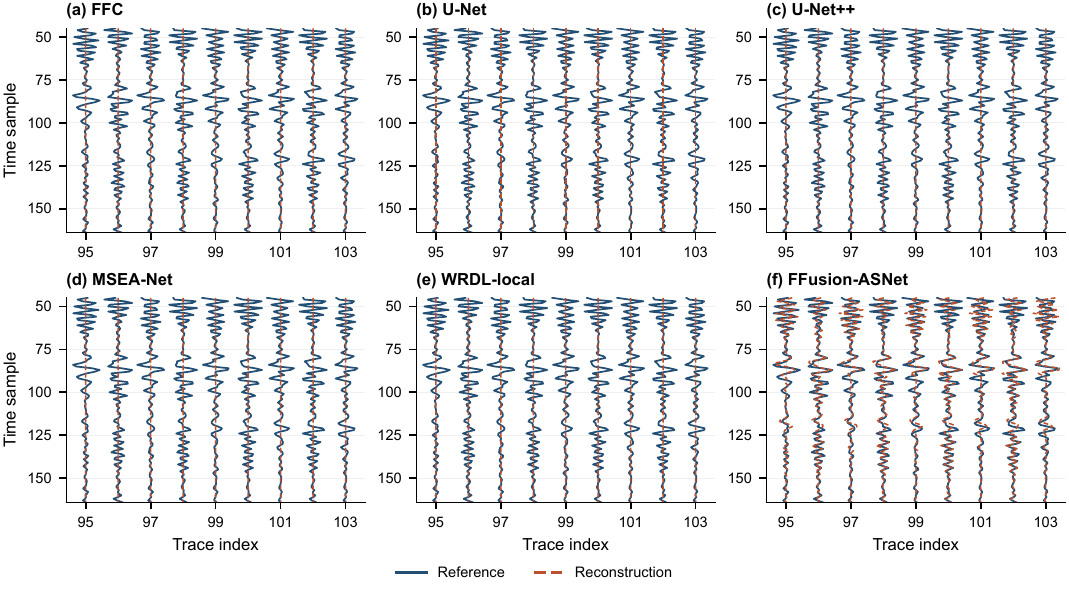}\hfill
	\caption{Waveforms on nine consecutive traces near the center of the nominal 50\% gap in SEG C3. Solid blue curves show the reference and dashed orange curves show the reconstruction on the same traces. All methods use the same display gain. Panels (a)--(f) correspond to FFC, U-Net, U-Net++, MSEA-Net, WRDL-local, and FFusion-ASNet, respectively.}
	\label{fig:exp_waveforms}
\end{figure*}

\begin{figure*}[!tp]
	\centering
	\includegraphics[width=0.98\linewidth]{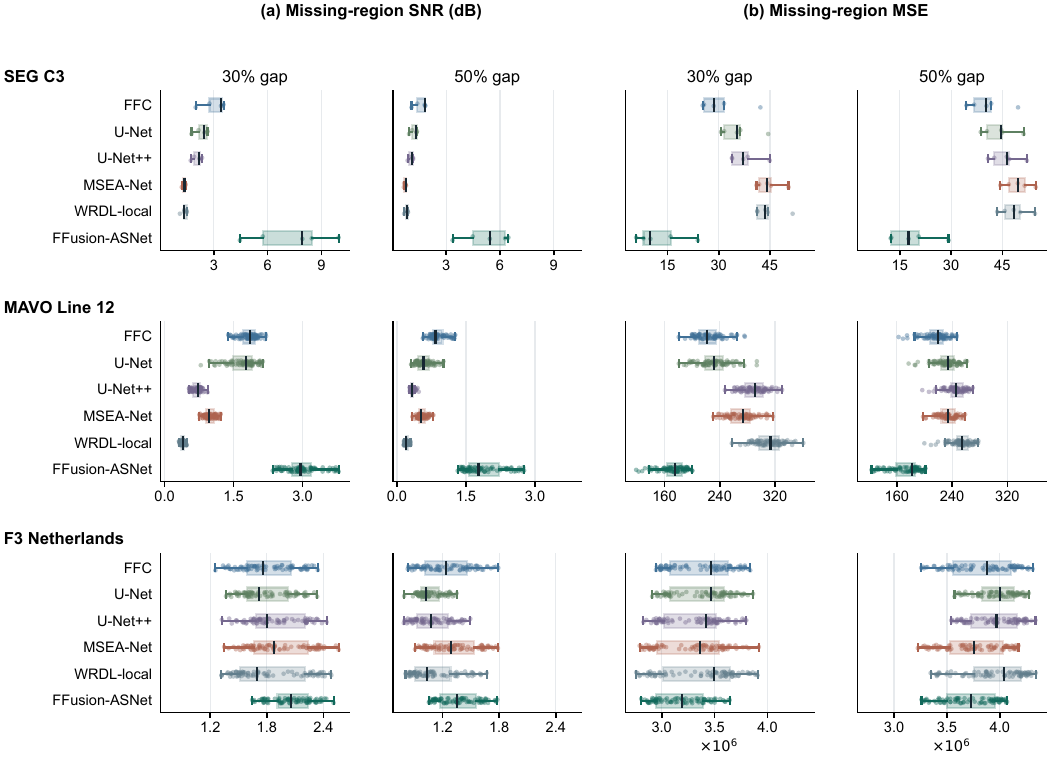}
	\caption{Distributions of missing-region SNR (dB) and MSE for SEG C3, MAVO, and F3 (top to bottom). Panel (a) shows SNR and panel (b) shows MSE. Within each panel, columns correspond to nominal missing ratios of 30\% and 50\% from left to right. Each dot represents one held-out shot or inline. For SEG C3, the ten receiver lines per shot are pooled before computing either metric. Boxes span the interquartile range, and the line inside each box marks the median. MSE is computed from clipped amplitudes and reported in units of $10^6$ for F3.}
	\label{fig:exp_group_errors}
\end{figure*}

\subsubsection{Mobil AVO Field Data Experiments}

As shown in Fig.~\ref{fig:exp_mavo_recon}(a), a band of dipping events crosses the missing interval from later times on the left to earlier times on the right in MAVO shot 961. The central interruption is particularly clear for U-Net++ and WRDL-local in (e) and (g). FFC, U-Net, and MSEA-Net recover portions of the dipping band, although individual events fade toward the center. In (h), the dominant dipping arrival remains traceable from one observed flank to the other across the 56 missing traces. The enlarged reconstruction results in Fig.~\ref{fig:exp_mavo_detail} provide a closer view of the dipping events within the gap. Fig.~\ref{fig:exp_mavo_fk} shows the corresponding F--K comparison.

Across the 79 held-out shot gathers, the proposed method achieves pooled SNRs of 2.977 and 1.855 dB at the nominal 30\% and 50\% window-relative gap widths, respectively. Compared with FFC, the strongest comparison method in both settings, the SNR gains are 1.160 and 0.979 dB, respectively, with MSE reductions of 23.44\% and 20.18\%. The core MSE reductions reach 33.47\% and 30.93\%, indicating that the advantage extends to the central portion of the gap. The patch-level evaluation also favors FFusion-ASNet at the three larger gap ratios.

\begin{table*}[!tp]
	\centering
	\caption{Patch-level SNR (dB) at different nominal contiguous missing ratios. Bold entries denote the highest SNR for each setting.}
	\label{tab:slice_rank_summary}
	\small
	\begin{tabular}{lrrrrrrrr}
		\hline
		Method & \multicolumn{4}{c}{SEG C3} & \multicolumn{4}{c}{MAVO} \\
		& 10\% & 30\% & 50\% & 70\% & 10\% & 30\% & 50\% & 70\% \\
		\hline
		FFC & 2.581 & 2.175 & 1.217 & 0.595 & 2.443 & 1.309 & 0.948 & 0.741 \\
		U-Net & 4.397 & 1.865 & 0.998 & 0.709 & 2.451 & 1.308 & 0.894 & 0.580 \\
		U-Net++ & 4.949 & 1.680 & 0.920 & 0.636 & \textbf{3.298} & 0.970 & 0.528 & 0.510 \\
		MSEA-Net & 5.593 & 1.222 & 0.680 & 0.468 & 2.148 & 1.203 & 0.759 & 0.647 \\
		WRDL-local & 4.002 & 1.236 & 0.692 & 0.475 & 1.731 & 0.611 & 0.301 & 0.273 \\
		FFusion-ASNet & \textbf{8.591} & \textbf{6.341} & \textbf{4.642} & \textbf{1.999} & 3.202 & \textbf{2.149} & \textbf{1.938} & \textbf{1.263} \\
		\hline
	\end{tabular}
\end{table*}

\subsubsection{Netherlands F3 Field Data Experiments}

On F3 inline 660 (array index 560), the 64-trace gap occupies a narrow strip of the displayed section [Fig.~\ref{fig:exp_f3_recon}(b)]. Several reflectors extend into this strip in both the MSEA-Net and FFusion-ASNet reconstructions, but their amplitudes decrease toward the center, as shown in Fig.~\ref{fig:exp_f3_detail}. The missing-trace SNRs for this inline are 1.331 and 1.344~dB for MSEA-Net and FFusion-ASNet, respectively, consistent with the small visual difference. Fig.~\ref{fig:exp_f3_fk} gives the corresponding spectral comparison.

On the 80 full-section test cases, FFusion-ASNet achieves pooled SNRs of 2.049 and 1.355 dB at the nominal 30\% and 50\% window-relative gap widths, respectively. Its improvements over MSEA-Net are approximately 0.137 and 0.048 dB. The corresponding MSE reductions relative to MSEA-Net are 3.11\% and 1.11\%, while the core MSE reductions are 6.82\% and 3.94\%. The SNR improvements on F3 are smaller than those on SEG C3 and MAVO.

\begin{table*}[!tp]
	\centering
	\caption{MAVO patch ablations with a fixed spectral kernel layout. SNR is in dB and core MSE is in squared clipped-amplitude units. The configuration with nine active links, the full objective, and bilateral minimum weighting is the shared reference for all three comparisons. Bold values indicate the best results within each group.}
	\label{tab:ablation}
	\small
	\setlength{\tabcolsep}{8pt}
	\begin{tabular}{@{}lrrrr@{}}
		\toprule
		& \multicolumn{2}{c}{30\% gap} & \multicolumn{2}{c}{50\% gap} \\
		\cmidrule(lr){2-3}\cmidrule(lr){4-5}
		Variant & SNR $\uparrow$ & Core MSE $\downarrow$ & SNR $\uparrow$ & Core MSE $\downarrow$ \\
		\midrule
		\multicolumn{5}{@{}l}{\textit{Interbranch links with the full objective}} \\
		All links disabled & 1.255 & 244.87 & 0.894 & 276.29 \\
		Nine $A\to B$ links enabled & \textbf{1.925} & \textbf{202.01} & \textbf{1.617} & \textbf{226.14} \\
		\midrule
		\multicolumn{5}{@{}l}{\textit{Training objective with nine active links}} \\
		Huber & 1.519 & 227.06 & 1.255 & 257.04 \\
		Huber + full-window F--K & 1.648 & 216.12 & 1.324 & 248.02 \\
		Huber + bilateral complex spectrum & 1.396 & 232.90 & 1.320 & 250.81 \\
		Full objective & \textbf{1.925} & \textbf{202.01} & \textbf{1.617} & \textbf{226.14} \\
		\midrule
		\multicolumn{5}{@{}l}{\textit{Spectral weighting with nine active links and the full objective}} \\
		Uniform & 1.563 & 226.19 & 0.966 & 278.08 \\
		Single flank & 1.783 & 215.30 & 1.460 & 239.93 \\
		Bilateral mean & 1.816 & 210.31 & 1.465 & 237.80 \\
		Bilateral minimum & \textbf{1.925} & \textbf{202.01} & \textbf{1.617} & \textbf{226.14} \\
		\bottomrule
	\end{tabular}
\end{table*}

\subsection{Waveform Fidelity and Reconstruction Stability}
\label{subsec:waveform_stability}

Fig.~\ref{fig:exp_waveforms} compares the reconstructed and reference waveforms along selected traces near the center of the gap on SEG C3. FFusion-ASNet recovers the peak amplitudes and waveform variations more accurately across the selected traces.

To complement the pooled SNR results, Fig.~\ref{fig:exp_group_errors} shows the distributions of missing-region SNR and MSE across held-out shots in SEG C3 and MAVO and held-out inlines in F3.

\subsection{Performance Under Different Missing Ratios}
\label{subsec:missing_ratios}

To examine the dependence of reconstruction accuracy on gap width, we evaluate the six methods at nominal missing ratios of 10\%, 30\%, 50\%, and 70\% in the patch-level tests on SEG C3 and MAVO. Table~\ref{tab:slice_rank_summary} reports the patch results. 

On SEG C3, the proposed method achieves the highest SNR at all four missing ratios, with gains of 2.998, 4.166, 3.425, and 1.290 dB over the strongest comparison method at each ratio, respectively. On MAVO, U-Net++ achieves the highest SNR at 10\%, exceeding FFusion-ASNet by 0.096 dB. FFusion-ASNet ranks first at 30\%, 50\%, and 70\%, with gains of 0.840, 0.990, and 0.522 dB, respectively, over FFC. At 70\%, the SNR of FFusion-ASNet remains 1.999 dB on SEG C3 and 1.263 dB on MAVO.

\begin{figure*}[!tp]
	\centering
	\includegraphics[width=0.98\linewidth]{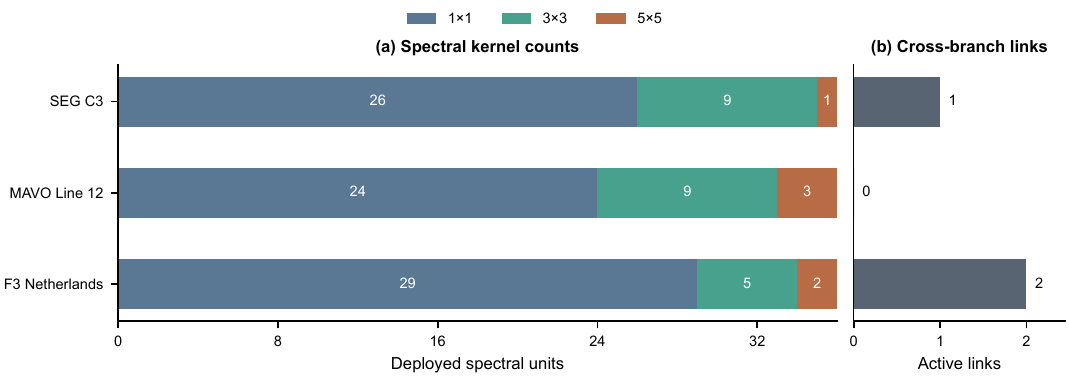}
	\caption{Architectures selected for the main experiments on SEG C3, MAVO, and F3. (a) Distribution of kernel sizes across the 36 spectral units in each network. (b) Number of active interbranch links.}
	\label{fig:alpha_plot}
\end{figure*}

Fig.~\ref{fig:alpha_plot} summarizes the architectures used in the main experiments. Of the 36 spectral units in each network, 10 on SEG C3, 12 on MAVO, and 7 on F3 use kernels larger than $1\times1$. The corresponding networks retain one, zero, and two interbranch links, respectively. A $1\times1$ kernel mixes channels at a single F--K coordinate, whereas larger kernels also combine information from neighboring coordinates. Section~\ref{sec:discussion} examines kernel placement, interbranch connections, and spectral supervision on MAVO.

\section{Discussion}
\label{sec:discussion}

\subsection{Ablation Study}
\label{subsec:ablation_study}

We use the FFusion-ASNet framework described in Section~II to examine spectral kernel placement, interbranch exchange, the training objective, and the weighting of the gap-local complex residual on Mobil AVO Line~12 (MAVO). We fix the discrete architecture of each variant and train its weights from scratch for 70 epochs.

\begin{figure*}[!tp]
	\centering
	\includegraphics[width=0.98\linewidth]{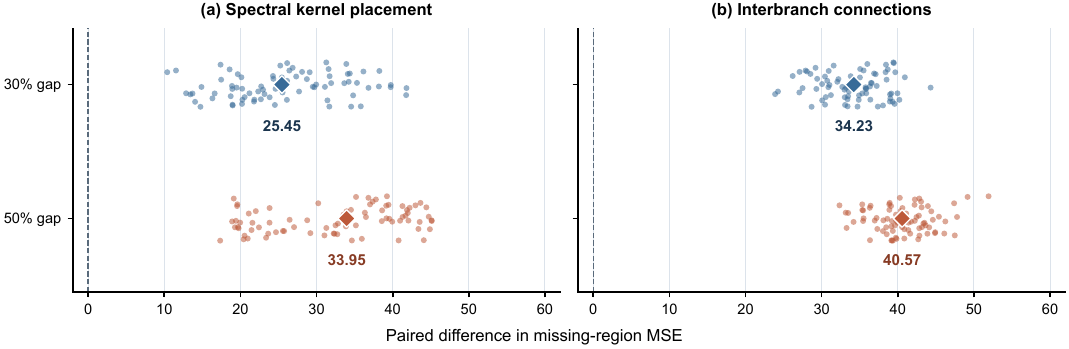}
	\caption{Paired differences in missing-region MSE on MAVO at 30\% and 50\% gaps. Each dot represents one of 79 held-out shots, with errors pooled over patches and gap positions. Diamonds and numerical labels indicate medians. (a) MSE for the shuffled layout minus MSE for the searched layout. Both networks omit interbranch links. (b) MSE with all nine $A\to B$ links disabled minus MSE with them enabled, using a fixed spectral kernel layout. Positive values favor the searched layout in (a) and the enabled links in (b).}
	\label{fig:disc_arch_pair}
\end{figure*}

For each gap width, we evaluate the same 1,738 patches from 79 held-out shots. Placing a gap at the left, center, and right of each patch gives 5,214 test cases per width. We pool the reference energy and squared error over all missing samples to compute SNR. For the paired comparisons, we first pool the missing-region errors by shot and then compute the difference in MSE for each shot (Fig.~\ref{fig:disc_arch_pair}).

\subsubsection{Spectral kernel placement and interbranch links}

Architecture search selects 10, 12, and 7 kernels larger than $1\times1$ on SEG C3, MAVO, and F3, respectively, and retains one, zero, and two interbranch links (Fig.~\ref{fig:alpha_plot}). A $1\times1$ spectral convolution mixes channels at a single frequency--wavenumber coordinate, whereas larger kernels also aggregate information from neighboring coordinates. On MAVO, the two branches share part of the encoder and contribute to the final fusion without exchanging features between residual blocks. This layout allows us to examine kernel placement at a fixed parameter count.

We permute the selected kernel sizes within each MAVO branch. The permutation changes 18 of the 36 assignments while preserving the number of kernels of each size in each branch and the total of 19.06 million parameters. Both layouts use the 21,000 patches selected from 30,000 candidates in the main MAVO experiment. The selected patches have variance above the 30th percentile and more than 1\% nonzero samples. We use $\lambda_{\mathrm{bil}}=11.1973$, apply no weight decay, and accumulate gradients over two minibatches of eight patches per update.

At the 30\% and 50\% gaps, the searched layout achieves pooled SNRs of 2.149 and 1.938~dB, respectively, compared with 1.608 and 1.310~dB for the shuffled layout [Fig.~\ref{fig:disc_arch_pair}(a)]. The corresponding gains are 0.541 and 0.628~dB. The searched layout yields lower missing-region MSE on all 79 shots at both widths, with median paired reductions of 25.45 and 33.95. These results show that the placement of a fixed set of spectral kernels affects reconstruction accuracy for the two layouts tested. The paired differences describe variability across shots for this permutation. They do not quantify variability across independent training runs.

To examine feature exchange at every depth, we introduce a link from branch~A to branch~B after each of the nine residual blocks and compare this configuration with all nine links disabled. Both variants use the full objective and the same 36 spectral kernels, comprising 34 kernels of size $1\times1$, one of size $3\times3$, and one of size $5\times5$.

For the link, objective, and weighting comparisons in Table~\ref{tab:ablation}, we use 21,000 training patches without variance screening, accumulate gradients over two minibatches of 16 patches per update, and apply a weight decay of $10^{-4}$ to convolution kernels. For the objective and weighting comparisons, we use the same initial network weights and keep all nine links active.

Enabling the links increases pooled SNR by 0.670 and 0.723~dB at the 30\% and 50\% gaps, respectively. All 79 shots show lower missing-region MSE at both widths, with median paired reductions of 34.23 and 40.57 [Fig.~\ref{fig:disc_arch_pair}(b)]. The links increase the parameter count from 17.79 to 18.39 million. The comparison therefore captures the combined effects of feature exchange and additional capacity.

\subsubsection{Full-window F--K and gap-local complex-spectral losses}

We retain the trace--time Huber loss and independently include or omit the two spectral terms (Table~\ref{tab:ablation}). Adding the bilateral term to Huber alone lowers SNR from 1.519 to 1.396~dB at the 30\% gap and raises it from 1.255 to 1.320~dB at the 50\% gap. With the full-window F--K term present, the bilateral term improves SNR by 0.277 and 0.293~dB, respectively. Core MSE falls from 216.12 to 202.01 at the 30\% gap and from 248.02 to 226.14 at the 50\% gap, corresponding to reductions of 6.53\% and 8.82\%.

The combined objective achieves the highest SNR and lowest core MSE among the four objectives at both widths. The two spectral terms constrain different aspects of the reconstruction. The full-window F--K loss compares spectral magnitudes over the entire patch. The bilateral term penalizes complex residuals within the gap at spectral coordinates supported by both flanks. It remains sensitive to phase discrepancies even when the predicted and reference magnitudes agree.

\begin{table}[!tp]
	\centering
	\caption{Pooled missing-region SNR (dB) on MAVO. Main reports the FFusion-ASNet results from the main experiments. Base and Bilateral form a matched loss comparison with nine active links. Base combines Huber and full-window F--K supervision. Bilateral adds the gap-local complex-spectral term.}
	\label{tab:disc_cross_loss}
	\small
	\setlength{\tabcolsep}{4pt}
	\begin{tabular}{@{}llrrr@{}}
		\toprule
		Evaluation & Gap & Main & Base & Bilateral \\
		\midrule
		Patch & 30\% & 2.149 & 1.648 & 1.925 \\
		& 50\% & 1.938 & 1.324 & 1.617 \\
		\midrule
		Full section & 30\% & 2.977 & 2.166 & 2.496 \\
		& 50\% & 1.855 & 1.251 & 1.505 \\
		\bottomrule
	\end{tabular}
\end{table}

Table~\ref{tab:disc_cross_loss} extends the patch comparison to full MAVO shot gathers. The Base and Bilateral patch scores repeat the corresponding entries in Table~\ref{tab:ablation}. The patch scores pool three gap positions, whereas the full-section scores use centered gaps. On full gathers, adding the bilateral term to the base objective raises SNR from 2.166 to 2.496~dB at the 30\% gap and from 1.251 to 1.505~dB at the 50\% gap. These gains of 0.330 and 0.254~dB compare the two objectives at a fixed link configuration.

\begin{figure*}[!tp]
	\centering
	\includegraphics[width=0.98\linewidth]{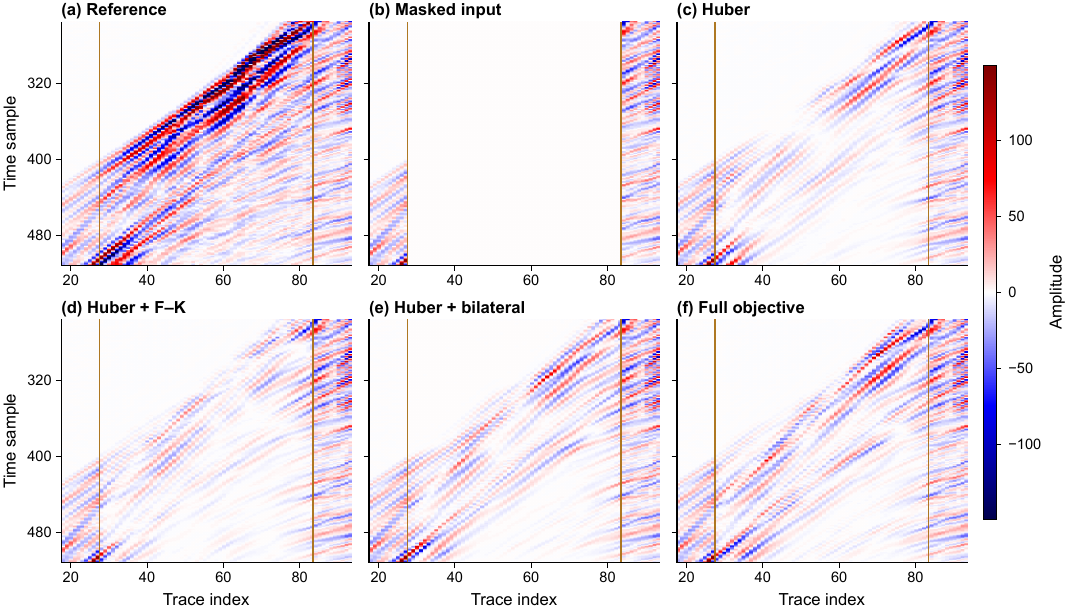}
	\caption{Training objectives on MAVO shot 961, patch 860 (zero-based), with traces 28--83 masked over time samples 256--511. All panels use amplitude limits of $\pm149$. (a) Clipped reference. (b) Masked input. (c) Huber. (d) Huber with full-window F--K supervision. (e) Huber with the bilateral term. (f) Full objective.}
	\label{fig:disc_loss_patch}
\end{figure*}

\begin{figure*}[!tp]
	\centering
	\includegraphics[width=0.98\linewidth]{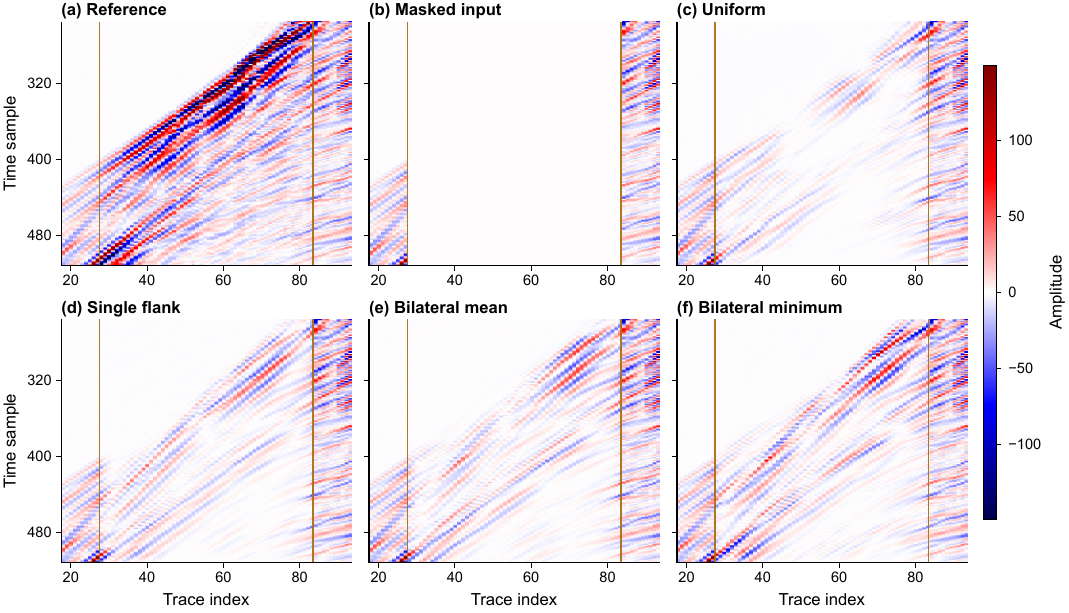}
	\caption{Spectral weighting on the same MAVO patch and amplitude scale as in Fig.~\ref{fig:disc_loss_patch}. (a) Clipped reference. (b) Masked input. (c) Uniform. (d) Single flank. (e) Bilateral mean. (f) Bilateral minimum.}
	\label{fig:disc_coherence_patch}
\end{figure*}

\begin{figure*}[!tp]
	\centering
	\includegraphics[width=0.98\linewidth]{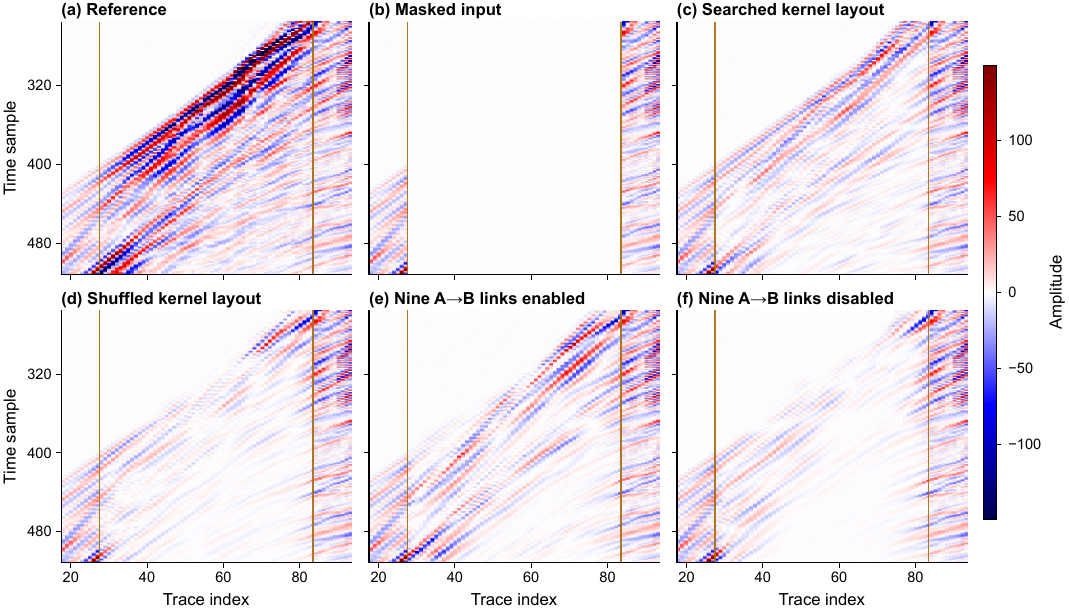}
	\caption{MAVO reconstructions for the same 56-trace gap and amplitude scale as in Fig.~\ref{fig:disc_loss_patch}. (a) Clipped reference. (b) Masked input. (c) FFusion-ASNet with the searched kernel layout from the main experiment (epoch~70). (d) The same kernels shuffled within each branch (validation-selected epoch~4). Neither (c) nor (d) uses interbranch links. (e), (f) Reconstructions with a separate fixed kernel layout and all nine $A\to B$ links enabled and disabled, respectively.}
	\label{fig:disc_arch_patch}
\end{figure*}

\subsubsection{Bilateral coherence weighting}

With all three loss terms in place, we vary the weight assigned to the gap-local complex residual. At positive frequencies, we use unit weights, the weight $w_s$ of one flank from Eq.~(\ref{eq:bilateral_single_weight}), the arithmetic mean of $w_{\mathrm L}$ and $w_{\mathrm R}$, or their pointwise minimum. All four rules exclude zero frequency and require at least eight observed traces on each side. The single-flank rule alternates sides within shuffled minibatches.

We calibrate the auxiliary loss coefficient to account for differences in gradient magnitude. For each of four minibatches from $\mathcal D_W$, we compute the gradient norm of the auxiliary loss with respect to the reconstruction. We divide the norm for the bilateral minimum by the corresponding norm for each alternative. Multiplying the reference coefficient of 4.1994 by the median of the four ratios gives $\lambda_{\mathrm{bil}}$ values of 0.0394, 0.9897, and 1.0994 for uniform, single-flank, and mean weighting, respectively.

The bilateral minimum yields the highest SNR and lowest core MSE at both widths (Table~\ref{tab:ablation}). Relative to uniform weighting, it improves SNR by 0.362 and 0.651~dB and reduces core MSE by 10.7\% and 18.7\% at the 30\% and 50\% gaps, respectively. The minimum also improves SNR over the bilateral mean by 0.109 and 0.152~dB. At the 50\% gap, the mean exceeds single-flank weighting by only 0.005~dB. Taking the minimum limits the contribution of spectral components that have strong support on only one flank. It can also downweight a continuous event if its energy shifts between time windows or wavenumbers across the gap.

\subsubsection{Matched reconstruction examples}

Figs.~\ref{fig:disc_loss_patch}--\ref{fig:disc_arch_patch} show the same held-out MAVO patch with a central gap of 56 traces. The dominant dipping event is easier to follow through the gap with the full objective [Fig.~\ref{fig:disc_loss_patch}(f)] than with Huber alone [Fig.~\ref{fig:disc_loss_patch}(c)]. Its amplitude remains weaker near the center than in the reference. Uniform weighting also leaves a weak central segment [Fig.~\ref{fig:disc_coherence_patch}(c)]. The full objective in Fig.~\ref{fig:disc_loss_patch}(f), the bilateral minimum in Fig.~\ref{fig:disc_coherence_patch}(f), and the enabled links in Fig.~\ref{fig:disc_arch_patch}(e) share the same reference reconstruction. The visual difference between the two kernel layouts in Fig.~\ref{fig:disc_arch_patch}(c) and (d) is subtle on this patch. Fig.~\ref{fig:disc_arch_pair}(a) summarizes the paired results across all 79 shots.

\begin{table*}[!tp]
	\centering
	\caption{Parameter count (millions), median latency per input window (ms), and pooled full-section SNR (dB) at the nominal 50\% gap. Latency is measured over 30 runs on an RTX 4090 D with a batch size of one.}
	\label{tab:cost}
	\small
	\setlength{\tabcolsep}{4.2pt}
	\begin{tabular}{@{}lrrrrrrrrr@{}}
		\toprule
		& \multicolumn{3}{c}{SEG C3} & \multicolumn{3}{c}{MAVO} & \multicolumn{3}{c}{F3} \\
		Method & Params. & Latency & SNR (dB) & Params. & Latency & SNR (dB) & Params. & Latency & SNR (dB) \\
		\midrule
		FFC & 9.61 & 13.28 & 1.553 & 9.61 & 13.21 & 0.876 & 9.61 & 13.46 & 1.240 \\
		U-Net & 0.52 & 2.65 & 1.202 & 0.52 & 3.09 & 0.584 & 0.52 & 3.02 & 1.062 \\
		U-Net++ & 36.62 & 4.83 & 1.030 & 36.62 & 6.12 & 0.336 & 36.62 & 7.69 & 1.086 \\
		MSEA-Net & 22.27 & 3.67 & 0.698 & 22.27 & 4.07 & 0.548 & 22.27 & 5.66 & 1.307 \\
		WRDL-local & 59.22 & 9.56 & 0.783 & 59.22 & 10.48 & 0.209 & 59.22 & 11.36 & 1.092 \\
		FFusion-ASNet & 19.98 & 32.53 & 4.981 & 19.06 & 32.54 & 1.855 & 19.75 & 31.61 & 1.355 \\
		\bottomrule
	\end{tabular}
\end{table*}

\begin{figure*}[!tp]
	\centering
	\includegraphics[width=0.98\linewidth]{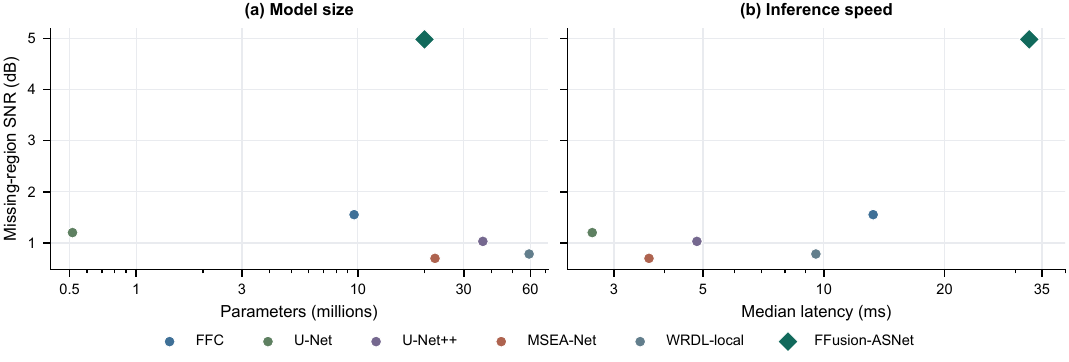}
	\caption{Accuracy and computational cost on SEG C3 with a nominal 50\% central gap. Both panels show pooled missing-region SNR in dB. Panel (a) plots SNR against parameter count, and panel (b) plots SNR against median inference latency per window. Each point represents one method. Latency was measured over 30 batch-one runs on an NVIDIA GeForce RTX 4090 D.}
	\label{fig:disc_efficiency}
\end{figure*}

\subsection{Computational Cost}
\label{subsec:computational_cost}

Table~\ref{tab:cost} reports the parameter counts, median latency per input window, and pooled full-section SNR of the six methods at the nominal 50\% gap. Fig.~\ref{fig:disc_efficiency} illustrates the trade-off on SEG C3. We measure latency over 30 runs with a batch size of one on an NVIDIA GeForce RTX 4090 D. Each measurement includes transfer to the GPU, normalization, forward inference, decoding, and transfer back to the CPU. The timings exclude architecture search and training.

FFusion-ASNet has 19.06--19.98 million parameters across the three datasets, compared with 9.61 million for FFC. Its median latency is 31.61--32.54~ms per window, or 2.35--2.46 times that of FFC. On SEG C3, FFusion-ASNet increases pooled SNR from 1.553 to 4.981~dB relative to FFC. On MAVO, the corresponding increase is from 0.876 to 1.855~dB.

The accuracy gain is smaller on F3. FFusion-ASNet achieves 1.355~dB, compared with 1.240~dB for FFC and 1.307~dB for MSEA-Net, the strongest baseline on this dataset. Relative to MSEA-Net, FFusion-ASNet reduces core MSE by 3.94\%, while median latency increases from 5.66 to 31.61~ms per window. The 0.048~dB SNR gain on F3 thus comes at 5.58 times the per-window latency of MSEA-Net.

\section{Conclusion}
\label{sec:conclusion}

We developed FFusion-ASNet for seismic data interpolation with large contiguous gaps. The network employs an asymmetric dual-branch architecture with multiscale spectral convolutions. Differentiable architecture search jointly determines the spectral kernel sizes and interbranch connections. The bilateral coherence-weighted complex-spectral loss uses local F--K coherence estimated from adjacent observed traces to weight magnitude and phase errors within the missing region.

In full-section tests, FFusion-ASNet achieved higher pooled SNR and lower mean squared error than all baseline methods across the datasets and gap widths evaluated. The error reductions extended to the gap interior, where the missing traces are farthest from observations. The SNR gains were largest on the synthetic data and smallest on the field inline sections. In the Mobil AVO architecture without interbranch links, the searched kernel arrangement outperformed a shuffled arrangement with the same parameter count. In a separate experiment using the earlier architecture with active interbranch links, adding bilateral supervision to the spatial and full-window spectral losses reduced errors in the gap interior.

Future work will investigate spectral weighting for seismic events with substantial slope variations across large gaps and extend the method to other missing-trace patterns.

\bibliographystyle{IEEEtran}
\IEEEtriggeratref{35}
\bibliography{ref_final}

@inproceedings{liu2019darts,
  title     = {{DARTS}: Differentiable Architecture Search},
  author    = {Liu, Hanxiao and Simonyan, Karen and Yang, Yiming},
  booktitle = {Proc. ICLR},
  year      = {2019}
}

@article{wang2016jstars_iwpocs,
  author  = {Benfeng Wang and Xiaohong Chen and Jingye Li and Jingjie Cao},
  title   = {An Improved Weighted Projection Onto Convex Sets Method for Seismic Data Interpolation and Denoising},
  journal = {IEEE J. Sel. Topics Appl. Earth Observ. Remote Sens.},
  volume  = {9},
  number  = {1},
  pages   = {228--235},
  year    = {2016},
  doi     = {10.1109/JSTARS.2015.2496374}
}

@InProceedings{ZhouUnet++2018,
	author={ Zhou, Zongwei  and  Siddiquee, Md Mahfuzur Rahman  and  Tajbakhsh, Nima  and  Liang, Jianming },
	title={{UNet++}: A Nested {U-Net} Architecture for Medical Image Segmentation},
	booktitle={Deep Learning in Medical Image Analysis and Multimodal Learning for Clinical Decision Support},
	year={2018},
	pages={3--11}
}

@inproceedings{LuFFC2020,
	author = {Chi, Lu and Jiang, Borui and Mu, Yadong},
	booktitle = {Adv. Neural Inf. Process. Syst.},
	pages = {4479--4488},
	title = {Fast {Fourier} Convolution},
	volume = {33},
	year = {2020}
}

@InProceedings{Suvorov_2022_WACV,
	author    = {Suvorov, Roman and Logacheva, Elizaveta and Mashikhin, Anton and Remizova, Anastasia and Ashukha, Arsenii and Silvestrov, Aleksei and Kong, Naejin and Goka, Harshith and Park, Kiwoong and Lempitsky, Victor},
	title     = {Resolution-Robust Large Mask Inpainting With {Fourier} Convolutions},
	booktitle = {Proc. IEEE/CVF WACV},
	year      = {2022},
	pages     = {2149-2159},
	DOI={10.1109/wacv51458.2022.00323}
}

@article{chen_5D2021,
  title = {{5D} Dealiased Seismic Data Interpolation Using Nonstationary Prediction-Error Filter},
  author = {Chen, Yangkang and Fomel, Sergey and Wang, Hang and Zu, Shaohuan},
  journal = {Geophysics},
  year = {2021},
  volume = {86},
  number = {5},
  pages = {V419--V429},
  doi = {10.1190/geo2020-0540.1}
}

@article{Zwartjes_Fourier2006,
	author = {Zwartjes, P. and Gisolf, A.},
	title = {{Fourier} reconstruction of marine-streamer data in four spatial coordinates},
	journal = {Geophysics},
	volume = {71},
	number = {6},
	pages = {V171-V186},
	year = {2006},
	doi = {10.1190/1.2348633}
}

@ARTICLE{Sacchi_InterpolationFourier1998,
	author={Sacchi, M.D. and Ulrych, T.J. and Walker, C.J.},
	journal={IEEE Trans. Signal Process.}, 
	title={Interpolation and extrapolation using a high-resolution discrete {Fourier} transform}, 
	year={1998},
	volume={46},
	number={1},
	pages={31-38},
	doi={10.1109/78.651165}
}

@article{Fomel_SeismicReflection2003,
	author = {Fomel, Sergey},
	title = {Seismic reflection data interpolation with differential offset and shot continuation},
	journal = {Geophysics},
	volume = {68},
	number = {2},
	pages = {733-744},
	year = {2003},
	DOI={10.1190/1.1816547}
}

@article{chengSeismicDataReconstruction2023,
  title = {Seismic Data Reconstruction Based on Multiscale Attention Deep Learning},
  author = {Cheng, Ming and Lin, Jun and Lu, Shaoping and Dong, Shiqi and Dong, Xintong},
  journal = {IEEE Trans. Geosci. Remote Sens.},
  year = {2023},
  volume = {61},
  doi={10.1109/TGRS.2023.3298431},
  note = {{Art.} no. 5914718}
}

@ARTICLE{Niu2022Lowrank,
	author={Niu, Xiao and Fu, Lihua and Zhang, Wanjuan and Li, Yanyan},
	journal={IEEE Trans. Geosci. Remote Sens.}, 
	title={Seismic Data Interpolation Based on Simultaneously Sparse and Low-Rank Matrix Recovery}, 
	year={2022},
	volume={60},
	doi={10.1109/TGRS.2021.3110600},
	note = {{Art.} no. 9100613}
}

@article{fang_Seismic2021,
  title = {Seismic Data Interpolation Based on {U-Net} with Texture Loss},
  author = {Fang, Wenqian and Fu, Lihua and Zhang, Meng and Li, Zhiming},
  journal = {Geophysics},
  year = {2021},
  volume = {86},
  number = {1},
  pages = {V41--V54},
  doi = {10.1190/geo2019-0615.1}
}

@article{he2021seismic,
  title = {Seismic Data Consecutively Missing Trace Interpolation Based on Multistage Neural Network Training Process},
  author = {He, Tao and Wu, Bangyu and Zhu, Xu},
  journal = {IEEE Geosci. Remote Sens. Lett.},
  year = {2022},
  volume = {19},
  DOI={10.1109/lgrs.2021.3089585},
  note = {{Art.} no. 7504105}
}

@article{herrmann_Nonparametric2008,
  title = {Non-Parametric Seismic Data Recovery with Curvelet Frames},
  author = {Herrmann, Felix J. and Hennenfent, Gilles},
  journal = {Geophys. J. Int.},
  year = {2008},
  volume = {173},
  number = {1},
  pages = {233--248},
  DOI={10.1111/j.1365-246x.2007.03698.x}
}

@article{huangSelfSupervisedDeepLearning2022,
  title = {Self-Supervised Deep Learning to Reconstruct Seismic Data With Consecutively Missing Traces},
  author = {Huang, He and Wang, Tengfei and Cheng, Jiubing and Xiong, Yineng and Wang, Chenlong and Geng, Jianhua},
  journal = {IEEE Trans. Geosci. Remote Sens.},
  year = {2022},
  volume = {60},
  note = {{Art.} no. 5911514}
}

@INPROCEEDINGS{PicettiAnti2021,
	author={Picetti, Francesco and Lipari, Vincenzo and Bestagini, Paolo and Tubaro, Stefano},
	booktitle={Proc. IEEE ICIP}, 
	title={Anti-Aliasing Add-On For Deep Prior Seismic Data Interpolation}, 
	year={2021},
	pages={1979--1983},
	doi={10.1109/ICIP42928.2021.9506749}
}

@inproceedings{ParkFKloss2022,
	author    = {Park, H. and Lee, J. and Min, D.},
	title     = {Reconstruction of Missing Seismic Data Using Coarse Refine Network with Upsampling and {F-K} Loss},
	booktitle = {Proc. 83rd EAGE Conf. Exhib.},
	year      = {2022},
	pages     = {1478--1482},
	DOI={10.3997/2214-4609.202210400}
}

@article{liu_Seismic2022,
  title = {Seismic Data Reconstruction via Wavelet-Based Residual Deep Learning},
  author = {Liu, Naihao and Wu, Lukun and Wang, Jiale and Wu, Hao and Gao, Jinghuai and Wang, Dehua},
  journal = {IEEE Trans. Geosci. Remote Sens.},
  year = {2022},
  volume = {60},
  DOI={10.1109/tgrs.2022.3152984},
  note = {{Art.} no. 4508213}
}

@article{liuConsecutivelyMissingSeismic2023,
  title = {Consecutively Missing Seismic Data Reconstruction Via Wavelet-Based {Swin} Residual Network},
  author = {Liu, Pei and Dong, Anguo and Wang, Changpeng and Zhang, Chunxia and Zhang, Jiangshe},
  journal = {IEEE Geosci. Remote Sens. Lett.},
  year = {2023},
  volume = {20},
  DOI={10.1109/lgrs.2023.3265755},
  note = {{Art.} no. 7502405}
}

@inproceedings{mandelli2018seismic,
  title = {Seismic Data Interpolation through Convolutional Autoencoder},
  author = {Mandelli, Sara and Borra, Federico and Lipari, Vincenzo and Bestagini, Paolo and Sarti, Augusto and Tubaro, Stefano},
  year = {2018},
  DOI={10.1190/segam2018-2995428.1},
  booktitle = {SEG Technical Program Expanded Abstracts},
  pages = {4101--4105}
}

@article{oliveira_Interpolating2018,
  title = {Interpolating Seismic Data with Conditional Generative Adversarial Networks},
  author = {Oliveira, Dario AB and Ferreira, Rodrigo S and Silva, Reinaldo and Brazil, Emilio Vital},
  journal = {IEEE Geosci. Remote Sens. Lett.},
  year = {2018},
  volume = {15},
  number = {12},
  pages = {1952--1956},
  DOI={10.1109/lgrs.2018.2866199}
}

@inproceedings{ronneberger_UNet2015,
	author    = {Olaf Ronneberger and Philipp Fischer and Thomas Brox},
	title     = {{U-Net}: Convolutional Networks for Biomedical Image Segmentation},
	booktitle = {Proc. MICCAI},
	address   = {Munich, Germany},
	year      = {2015},
	pages     = {234--241},
	doi       = {10.1007/978-3-319-24574-4\_28}
}

@article{spitz_Seismic1991,
  title = {Seismic Trace Interpolation in the F-X Domain},
  author = {Spitz, S.},
  journal = {Geophysics},
  year = {1991},
  volume = {56},
  number = {6},
  pages = {785--794},
  DOI={10.1190/1.1443096}
}

@article{tianFRUNetFeatureRestorationBased2025,
  title = {{FR-UNet}: A Feature Restoration-Based {UNet} for Seismic Data Consecutively Missing Trace Interpolation},
  author = {Tian, Yupeng and Fu, Lihua and Fang, Wenqian and Li, Tao},
  journal = {IEEE Trans. Geosci. Remote Sens.},
  year = {2025},
  volume = {63},
  note = {{Art.} no. 5904310}
}

@article{wang_Seismic2020,
  title = {Seismic Trace Interpolation for Irregularly Spatial Sampled Data Using Convolutional Autoencoder},
  author = {Wang, Yingying and Wang, Benfeng and Tu, Ning and Geng, Jianhua},
  journal = {Geophysics},
  year = {2020},
  volume = {85},
  number = {2},
  pages = {V119--V130},
  DOI={10.1190/geo2018-0699.1}
}

@inproceedings{Wang2018ResNet,
	author    = {Wang, Benfeng and Zhang, Ning and Lu, Wenkai and Zhang, Peng and Geng, Jianhua},
	title     = {Seismic data interpolation using deep learning based residual networks},
	booktitle = {Proc. 80th EAGE Conf. Exhib.},
	year      = {2018},
	pages     = {1--5},
	doi       = {10.3997/2214-4609.201800725}
}

@ARTICLE{LiConsecutively2022,
	author={Li, Xinze and Wu, Bangyu and Zhu, Xu and Yang, Hui},
	journal={IEEE Geosci. Remote Sens. Lett.}, 
	title={Consecutively Missing Seismic Data Interpolation Based on Coordinate Attention {Unet}}, 
	year={2022},
	volume={19},
	doi={10.1109/LGRS.2021.3128511},
	note = {{Art.} no. 3005005}
}

@article{wei2022big,
  title = {Big Gaps Seismic Data Interpolation Using Conditional {Wasserstein} Generative Adversarial Networks with Gradient Penalty},
  author = {Wei, Qing and Li, Xiangyang},
  journal = {Explor. Geophys.},
  year = {2022},
  volume = {53},
  number = {5},
  pages = {477--486},
  DOI={10.1080/08123985.2021.1992254}
}

@article{wei2022hybrid,
  title = {Hybrid Loss-Guided Coarse-to-Fine Model for Seismic Data Consecutively Missing Trace Reconstruction},
  author = {Wei, Xiaoli and Zhang, Chunxia and Wang, Hongtao and Zhao, Zixiang and Xiong, Deng and Xu, Shuang and Zhang, Jiangshe and Kim, Sang-Woon},
  journal = {IEEE Trans. Geosci. Remote Sens.},
  year = {2022},
  volume = {60},
  DOI={10.1109/tgrs.2022.3223421},
  note = {{Art.} no. 5923315}
}

@article{wu2023seismic,
  title = {Seismic Data Interpolation Using Deeply Supervised {U-Net++} with Natural Seismic Training Sets},
  author = {Wu, Geng and Liu, Yang and Liu, Cai and Zheng, Zhisheng and Cui, Yang},
  journal = {Geophys. Prospect.},
  year = {2023},
  volume = {71},
  number = {2},
  pages = {227--244},
  DOI={10.1111/1365-2478.13307}
}

@ARTICLE{Zhang_Nonconvex2019,
	author={Zhang, Wanjuan and Fu, Lihua and Liu, Qun},
	journal={IEEE Geosci. Remote Sens. Lett.}, 
	title={Nonconvex Log-Sum Function-Based Majorization--Minimization Framework for Seismic Data Reconstruction}, 
	year={2019},
	volume={16},
	number={11},
	pages={1776-1780},
	doi={10.1109/LGRS.2019.2909776}
}

@article{Ma_Three2013,
	author = {Ma, Jianwei},
	title = {Three-dimensional irregular seismic data reconstruction via low-rank matrix completion},
	journal = {Geophysics},
	volume = {78},
	number = {5},
	pages = {V181-V192},
	year = {2013},
	doi = {10.1190/geo2012-0465.1}
}

@article{yu2021attention,
  title = {Attention and Hybrid Loss Guided Deep Learning for Consecutively Missing Seismic Data Reconstruction},
  author = {Yu, Jiaxu and Wu, Bangyu},
  journal = {IEEE Trans. Geosci. Remote Sens.},
  year = {2022},
  volume = {60},
  DOI={10.1109/tgrs.2021.3068279},
  note = {{Art.} no. 5902108}
}

@article{wei_Seismic2024,
  title = {Seismic Data Interpolation via Denoising Diffusion Implicit Models With Coherence-Corrected Resampling},
  author = {Wei, Xiaoli and Zhang, Chunxia and Wang, Hongtao and Tan, Chengli and Xiong, Deng and Jiang, Baisong and Zhang, Jiangshe and Kim, Sang-Woon},
  journal = {IEEE Trans. Geosci. Remote Sens.},
  year = {2024},
  volume = {62},
  DOI={10.1109/tgrs.2024.3485573},
  note = {{Art.} no. 5933217}
}

@article{park2025generalization,
  title   = {Improving Generalization Performance of Deep Learning--Based Seismic Data Interpolation},
  author  = {Park, Jiho and Kim, Sooyoon and Seol, Soon Jee and Byun, Joongmoo},
  journal = {Geophys. Prospect.},
  year    = {2025},
  volume  = {73},
  number  = {5},
  pages   = {1534--1551},
  doi     = {10.1111/1365-2478.70020}
}

@article{yang2025targeted,
  title   = {A Deep-Learning-Based Targeted Interpolation Method for Seismic Data: A Consecutively Missing Trace {VSP} Case},
  author  = {Yang, Wen and Song, Qianggong and Li, Le and Li, Xiaobin and Cao, Zhonglin and Duan, Pengfei},
  journal = {IEEE Geosci. Remote Sens. Lett.},
  year    = {2025},
  volume  = {22},
  doi     = {10.1109/LGRS.2025.3565742},
  note    = {{Art.} no. 7506005}
}

@article{tian2026c2snet,
  title   = {{C2S-Net}: A Confidence-Guided Multi-Stage Network for Seismic Data Consecutively Missing Trace Interpolation},
  author  = {Tian, Yupeng and Fu, Lihua and Liu, Shuang and Yang, Zihan and Li, Hongwei},
  journal = {Artif. Intell. Geosci.},
  year    = {2026},
  volume  = {7},
  number  = {4},
  doi     = {10.1016/j.aiig.2026.100260},
  note    = {{Art.} no. 100260}
}

@article{wei2026diffspaformer,
  title   = {{Diff-SpaFormer}: Efficient Seismic Data Interpolation via Diffusion-Enhanced Sparse Attention Transformer},
  author  = {Wei, Xiaoli and Zhang, Chunxia and Jiang, Baisong and Di, Anxiang and Xiong, Deng and Wang, Changpeng and Zhang, Jiangshe and Gong, Mingming},
  journal = {IEEE Trans. Geosci. Remote Sens.},
  year    = {2026},
  volume  = {64},
  doi     = {10.1109/TGRS.2026.3743478},
  note    = {{Art.} no. 5921420}
}

@misc{jiang2026ssipocs,
  title        = {Spatial-Spectral Interactive {POCS} Network for Large-Gap Seismic Data Interpolation},
  author       = {Jiang, Baisong and Zhang, Chunxia and Di, Anxiang and Wei, Xiaoli and Zhao, Xiangyu and Xiong, Deng and Meng, Chuangji},
  note         = {{arXiv}:2611.00556},
  year         = {2026}
}

@IEEEtranBSTCTL{FFusionBSTcontrol,
  CTLdash_repeated_names   = "no",
  CTLuse_forced_etal       = "yes",
  CTLmax_names_forced_etal = "6",
  CTLnames_show_etal       = "1"
}

\clearpage
\raggedbottom
\begin{IEEEbiography}[{\includegraphics[width=1in,height=1.25in,keepaspectratio]{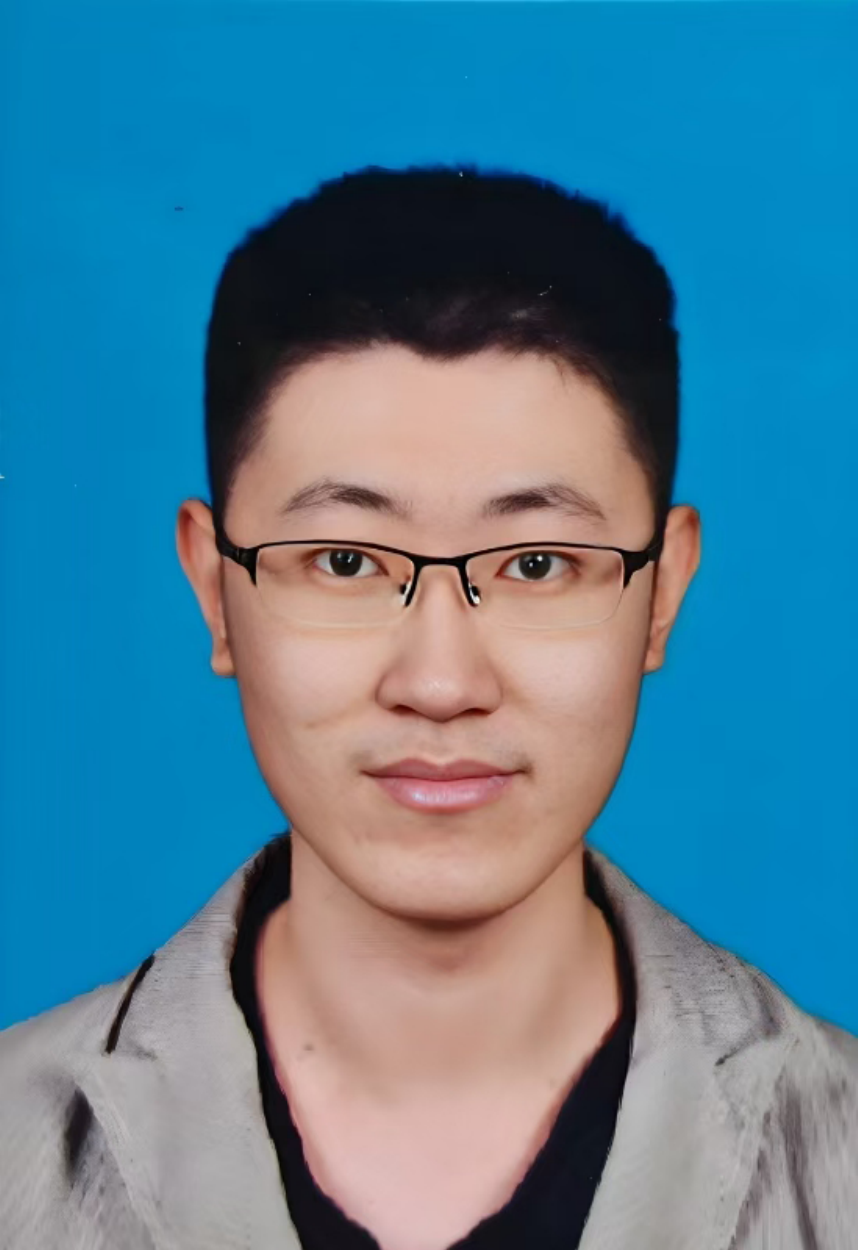}}]{Anxiang Di}
is currently pursuing the Ph.D. degree in statistics with the School of Mathematics and Statistics, Xi'an Jiaotong University, Xi'an, China.

His research interests include seismic data interpolation, convolutional neural networks (CNNs), and their applications in geophysical data analysis.
\end{IEEEbiography}
\vspace{0.08\textheight}

\begin{IEEEbiography}[{\includegraphics[width=1in,height=1.25in,keepaspectratio]{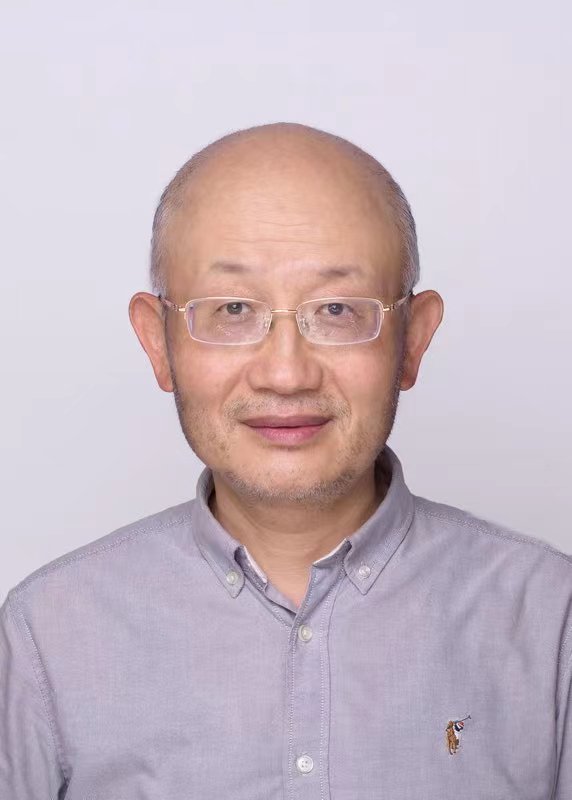}}]{Jiangshe Zhang}
received the M.S. and Ph.D. degrees in applied mathematics from Xi'an Jiaotong University, Xi'an, China, in 1987 and 1993, respectively.

He is currently a Professor with the Department of Statistics, Xi'an Jiaotong University. He has authored or co-authored one monograph and over 80 conference and journal publications on optimization and remote sensing image processing. His research interests include Bayesian statistics, global optimization, ensemble learning, and deep learning.
\end{IEEEbiography}
\vspace{0.08\textheight}

\begin{IEEEbiography}[{\includegraphics[width=1in,height=1.25in,keepaspectratio]{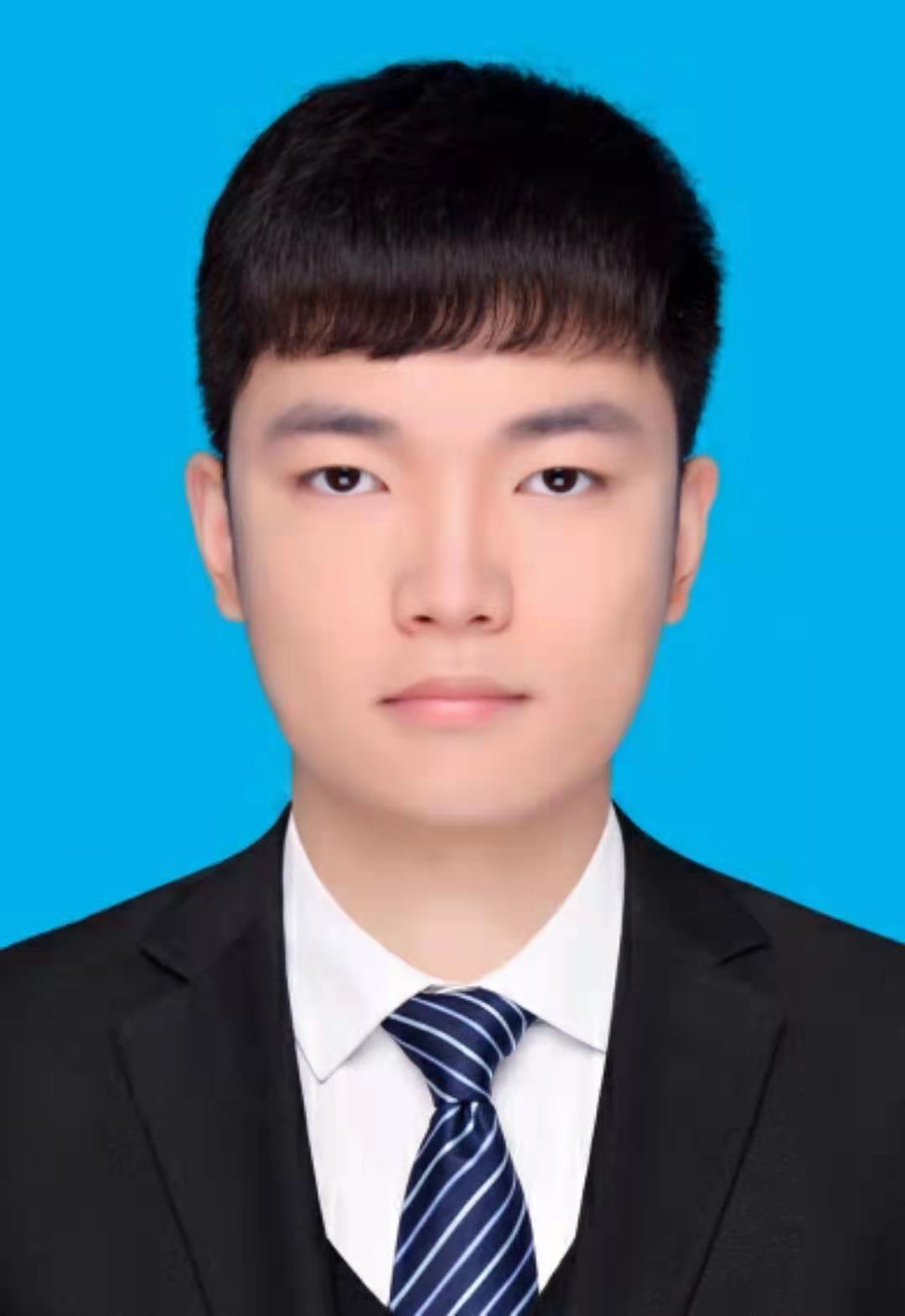}}]{Baisong Jiang}
is currently pursuing the Ph.D. degree in statistics with the School of Mathematics and Statistics, Xi'an Jiaotong University, Xi'an, China.

His research interests include seismic data reconstruction, deep learning, and image inpainting.
\end{IEEEbiography}
\vfill
\newpage
\begin{IEEEbiography}[{\includegraphics[width=1in,height=1.25in,keepaspectratio]{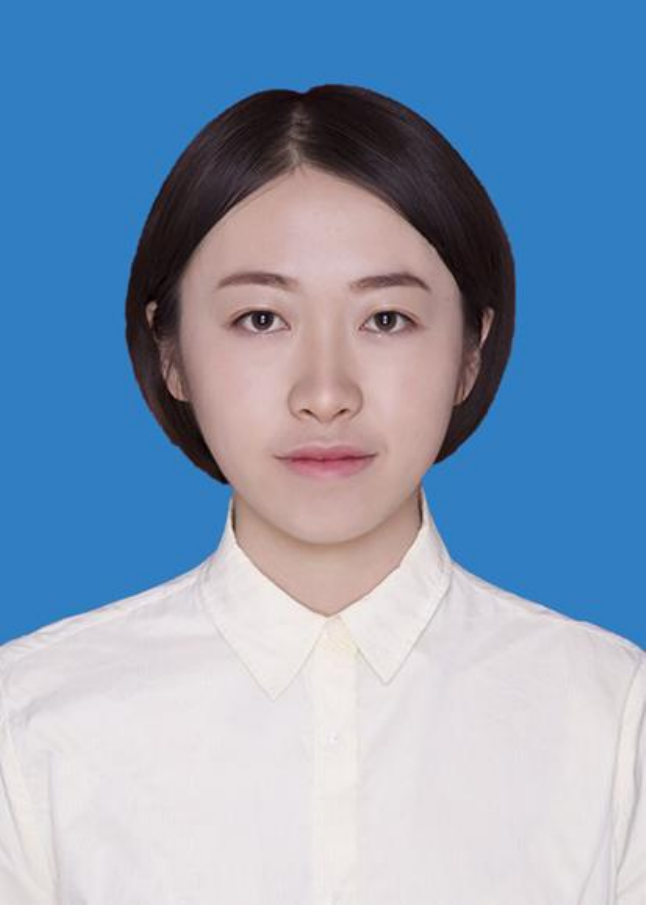}}]{Xiaoli Wei}
received the Ph.D. degree in statistics from the School of Mathematics and Statistics, Xi'an Jiaotong University, Xi'an, China, in 2025.

She is currently a Lecturer with the School of Business, Beijing Wuzi University, Beijing, China. Her research interests include seismic data processing, generative models, and interactive video object segmentation.
\end{IEEEbiography}
\vspace{0.08\textheight}

\begin{IEEEbiography}[{\includegraphics[width=1in,height=1.25in,keepaspectratio]{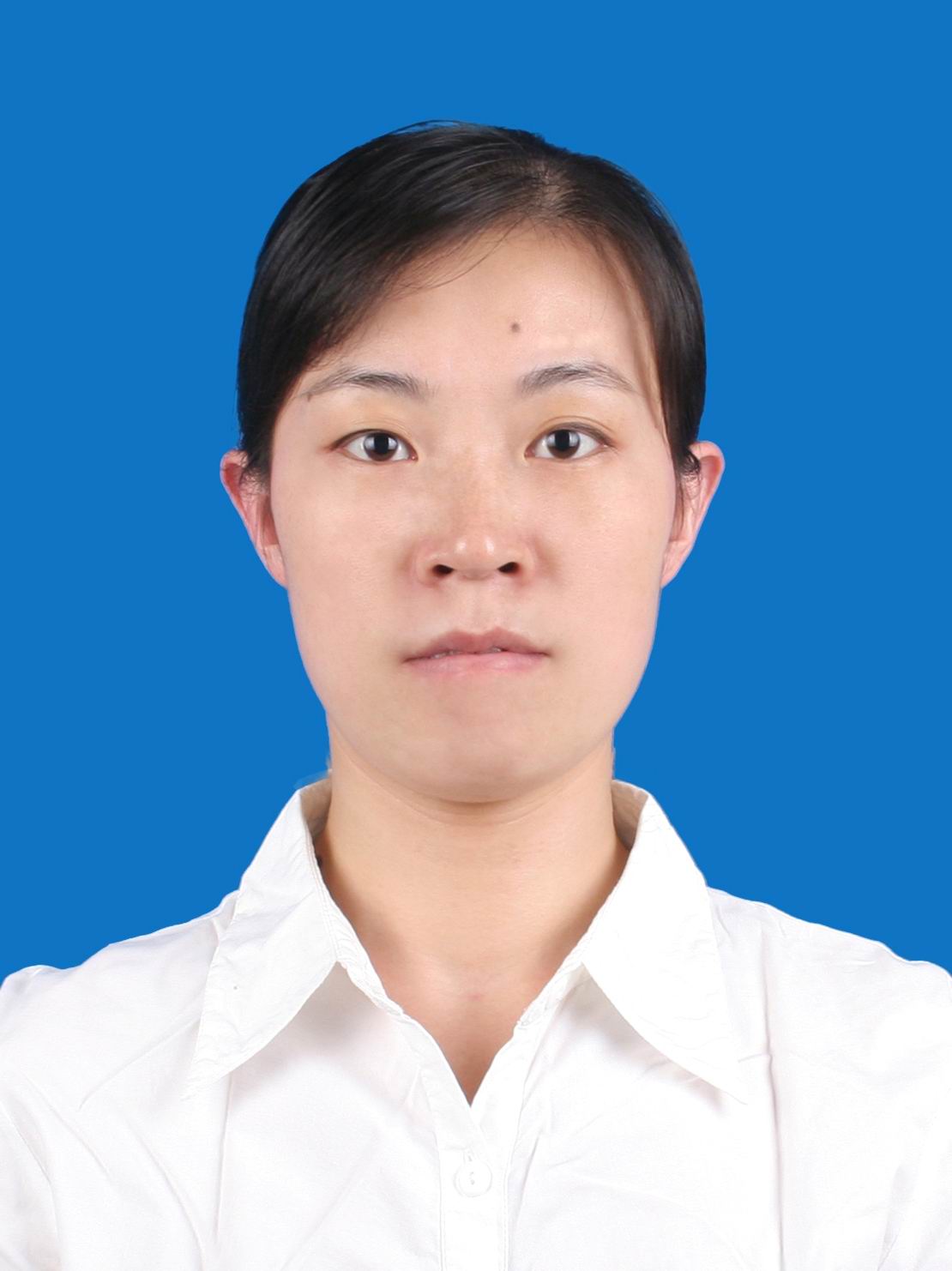}}]{Chunxia Zhang}
(Member, IEEE) received the Ph.D. degree in applied mathematics from Xi'an Jiaotong University, Xi'an, China, in 2010.

Currently, she is a Professor with the School of Mathematics and Statistics, Xi'an Jiaotong University. She has authored or co-authored about 60 journal articles on ensemble learning techniques and nonparametric regression. Her main research interests include deep learning, Bayesian statistics, and seismic data processing.
\end{IEEEbiography}
\vspace{0.08\textheight}

\begin{IEEEbiography}[{\includegraphics[width=1in,height=1.25in,keepaspectratio]{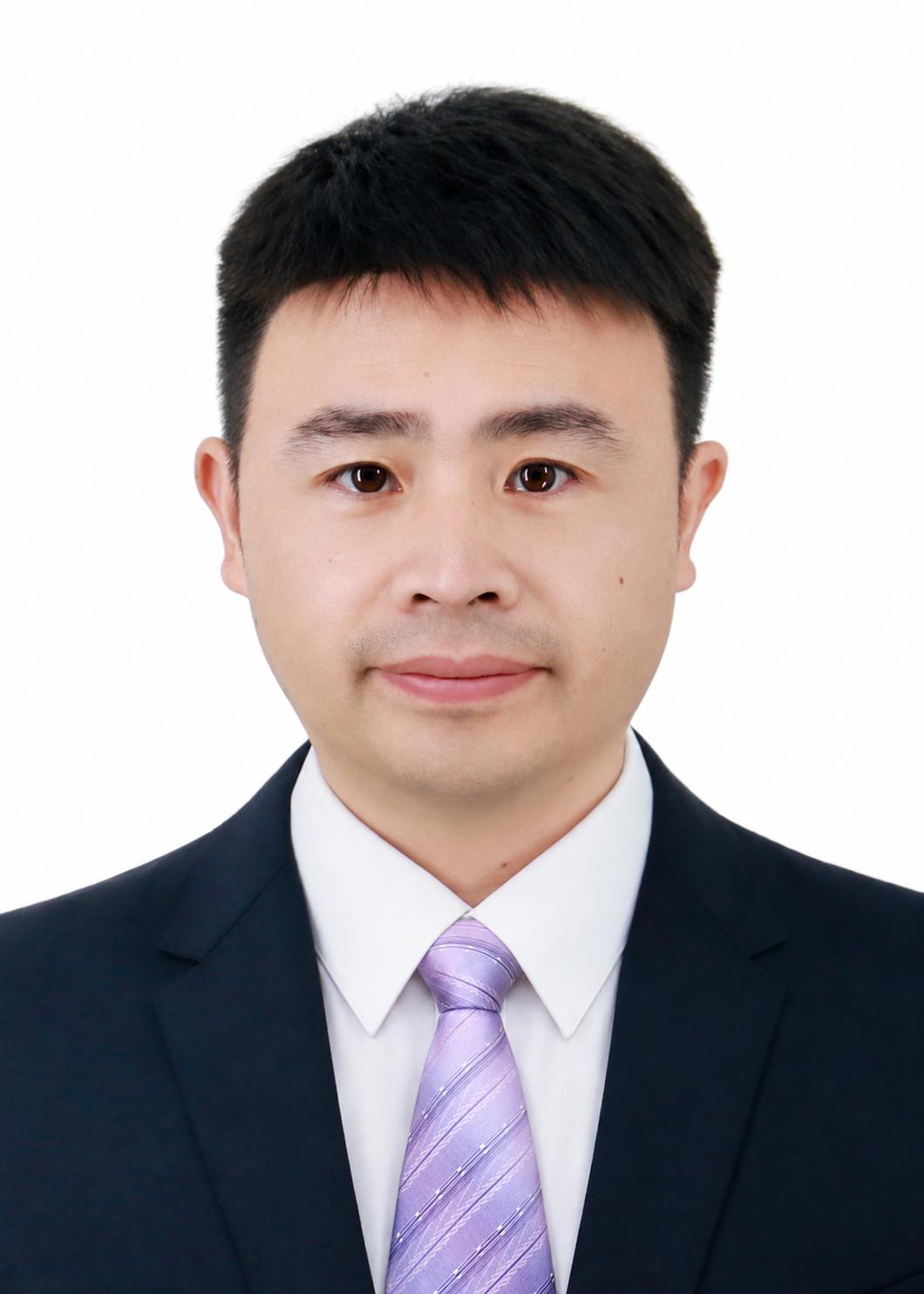}}]{Yuanzhong Chen}
holds a Ph.D. degree and is a Senior Engineer with BGP Inc., CNPC, China. His research focuses on signal processing for borehole seismic data acquired with fiber-optic sensors. He has led the development and field application of distributed acoustic sensing for vertical seismic profiling in several oilfields in China.

Dr. Chen is a member of the Society of Exploration Geophysicists, the European Association of Geoscientists and Engineers, and the Chinese Geophysical Society.
\end{IEEEbiography}
\vfill

\end{document}